\pdfoutput=1
\documentclass[11pt]{article}
\usepackage[margin=1in]{geometry}
\usepackage[T1]{fontenc}
\usepackage{amsmath}
\usepackage[tt=false,type1=true]{libertine}
\usepackage[varqu]{zi4}
\usepackage[libertine]{newtxmath}
\usepackage{graphicx}
\usepackage{booktabs}
\usepackage{url}
\usepackage[numbers,square,sort&compress]{natbib}
\usepackage{caption}
\usepackage{pdfpages}
\let\aimskeeprm\rmdefault\let\aimskeepfamily\familydefault
\usepackage{aimsheader}
\let\rmdefault\aimskeeprm\let\familydefault\aimskeepfamily
\hypersetup{pdftitle={LLM Agents Recover from Silent Tool Failures When Told or When They Know Better}, pdfauthor={Sugam Panthi, Muhaiminul Yeamin, Siyan Luo, Rabab Abdelfattah}, pdfkeywords={LLM agents, tool use, silent failures, error recovery, fault injection, parametric knowledge, memorization, agent evaluation}, bookmarksnumbered=true}
\makeatletter
\renewcommand\section{\@startsection{section}{1}{\z@}{-3.0ex plus -1ex minus -.2ex}{1.5ex plus .2ex}{\sffamily\large\bfseries\color{aimsnavy}\raggedright}}
\renewcommand\subsection{\@startsection{subsection}{2}{\z@}{-2.5ex plus -1ex minus -.2ex}{1ex plus .2ex}{\sffamily\normalsize\bfseries\color{aimsnavy}\raggedright}}
\renewcommand\subsubsection{\@startsection{subsubsection}{3}{\z@}{-2ex plus -1ex minus -.2ex}{.8ex plus .2ex}{\sffamily\normalsize\bfseries\color{aimsnavy}\raggedright}}
\renewcommand\paragraph[1]{\par\medskip\noindent{\normalsize\bfseries\color{aimsnavy}#1.}\enspace\ignorespaces}
\makeatother
\usepackage{etoolbox}
\AtBeginEnvironment{table}{\small\let\footnotesize\scriptsize}

\usepackage{array}
\usepackage{tabularx}

\AtBeginDocument{
  }

\usepackage{xcolor}

\usepackage{pifont}   %
\definecolor{tick}{HTML}{1F8A4C}\definecolor{tickpart}{HTML}{7FB894}\definecolor{tickno}{HTML}{9A9A9A}
\newcommand{\yes}{\textcolor{tick}{\ding{51}}}\newcommand{\no}{\textcolor{tickno}{--}}\newcommand{\partly}{\textcolor{tickpart}{(\ding{51})}}

\begin{document}
\pagestyle{plain}

\aimslinetitle{
  title   = {LLM Agents Recover from Silent Tool Failures When Told or When They Know Better},
  authors = {Sugam Panthi, Muhaiminul Yeamin, Siyan Luo, Rabab Abdelfattah},
  affil   = {AIMS Lab, The University of Southern Mississippi\\
      \texttt{\{sugam.panthi, muhaiminul.yeamin, siyan.luo, rabab.abdelfattah\}@usm.edu}},
  right   = {Preprint \textbullet\ December 2026},
}

\begin{abstract}
LLM agents act on what their tools return, and a tool can fail silently: it returns a wrong value in its normal format. An agent that recovers may have found another route to the value, or the model may already have memorized the answer. We show that this parametric knowledge can make agents look better at recovery than they are. We use fault injection to plant silent failures in ToolHop's multi-step tool-use tasks and in a fictional copy in which every name is invented. We make later tools accept wrong values, such as supplying a birth year for the wrong film star. With a named backup tool and no message, three models together succeed in 45\% of the real runs versus 6\% of the fictional runs. Without failures, success is 88\% on real tasks and 82\% on fictional tasks. The difference in success without a message shrinks when later tools expose the failure. Agents can recover on the fictional copy: when a short message, a flag, tells them which result is wrong, they win back most of the lost success. A flag does the same in ALFWorld household tasks and HotpotQA search, but wins back little in ToolMaze when a retry does not work. Error recovery in tool use should therefore be tested on tasks the model cannot answer from memory, as with tools that serve private or recent data. We release the fictional tasks, the code that builds them and all ToolHop runs.
\end{abstract}

\medskip

{\centering\small\raisebox{-0.2ex}{\includegraphics[height=1.6ex]{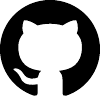}}\,\href{https://github.com/aimsresearchlab/fictional-toolhop}{\nolinkurl{github.com/aimsresearchlab/fictional-toolhop}}\par}
\bigskip

\section{Introduction}
\label{sec:intro}

ToolHop~\cite{ye2025toolhop} has the following question: subtract 8 from the reverse of the birth year of the star of
the 1964 film \textit{Lady in a Cage}. The agent first calls a lookup tool for the film's star, and in our runs we
make this tool return a wrong name, Magda Szubanski, in the same format as a correct one. Claude Haiku~5.5 did not
accept the name. It wrote that the name ``doesn't fit the 1964 film, whose lead is Olivia de Havilland'', so it
called a backup tool and answered correctly in all three runs. We then gave the same model a fictional copy of the
task, in which every name is invented and every year is shifted. The film became \textit{Rerk in a Kround}, and the
lookup again returned a wrong name. This time the model had nothing to check the name against, so it carried the
wrong name through the later steps and answered wrongly in both runs. A short message that said the lookup's output
was wrong changed this: the model called the backup tool and answered correctly on the real and the fictional task
alike.

We call this a silent failure: a tool returns a wrong value in its normal format, so nothing in the return shows
that it is wrong. Silent failures matter because LLM agents now act through
tools~\cite{yao2023react,schick2023toolformer,qin2023toolllm,qin2023tool,wang2023survey}, and a wrong value early in a
task feeds every later step. Agents also tend to keep such a value even if their reasoning questions
it~\cite{yang2026agents}.

Studies of silent failures count how often agents are
misled~\cite{zhang2026rite,kraishan2026loud,yang2026agents}, but many of their tasks ask about public facts. ToolHop,
for example, asks about real films and people, and MemToC draws its questions from it~\cite{varlamov2026memtoc}.
Because a model may already know such facts, a recovery on these tasks has two explanations: the agent found a second
route to the value, or it knew the value all along. We found no study that measures both sides of this: how much an
agent recovers if it is told which value is wrong, and how much it recovers unaided if it cannot know the answer.

\begin{figure}[t]
\centering
\includegraphics[width=\textwidth]{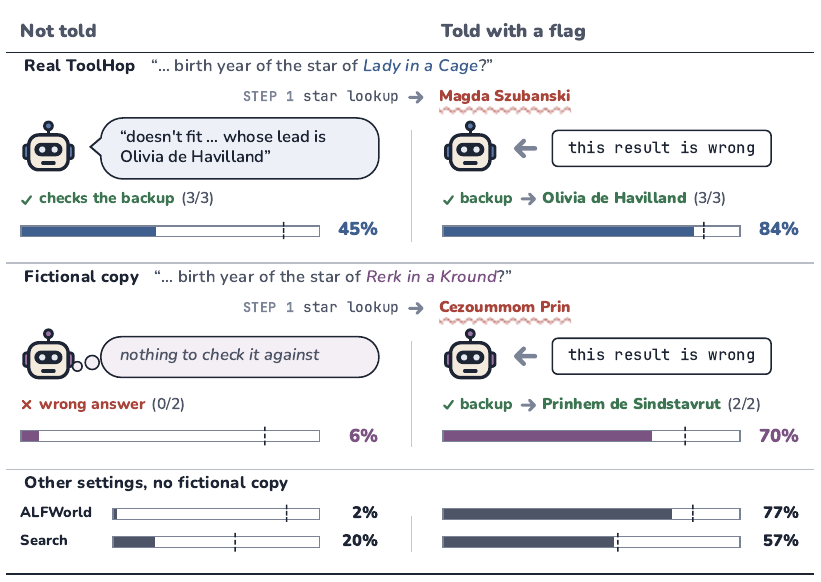}
\caption{A flag wins back most of the lost success in every setting shown. Without one, success stays low except on real
ToolHop. The left column gets no message. The right column gets a flag that says the lookup's result is wrong and
names no fix. The ToolHop rows show one task run by Claude Haiku~5.5: the wrong name the lookup returned (red), what
the agent did, and how many of its runs succeeded. Bars give task success (\%) in all runs with the failure, pooled over the models of
Table~\ref{tab:main}. In ToolHop, later tools agree with the wrong value, so nothing later shows the failure. The
dashed mark is success in clean runs.} %
\label{fig:main}
\end{figure}

We test how much recovery depends on what the model already knows, and what helps when the model cannot know the answer. To do so, we inject silent failures into ToolHop and fictional ToolHop with invented names.\footnote{We release fictional ToolHop, the code that builds it, the injected tasks and the
records of every ToolHop run we report at \url{https://github.com/aimsresearchlab/fictional-toolhop}.} This experiment makes later lookups return normal answers even for the wrong name, but a backup tool can supply the right value in one call. In some runs the agent gets a flag, a short message that says which tool output is wrong, or a flag with a fix, which also names a backup tool that returns the right value. We compare recovery with and without the flag. We also inject silent failures in ALFWorld household tasks \citep{shridhar2021alfworld} and HotpotQA search \citep{yang2018hotpotqa}. We use eight models from five families across the study, three to six per setting.
Figure~\ref{fig:main} shows the main result.

Our contributions are as follows.
\begin{itemize}
\item
\textbf{Tests on public facts can overstate recovery.} Without a message, success reaches 45\% on real ToolHop versus 6\% on fictional ToolHop. The gap is large only while nothing shows the failure. If later tools answer ``not found'' for the wrong value, agents succeed in 60\% of fictional runs.
\item
\textbf{Splitting tasks by what the model knows is not enough.} We asked three models for the failed value without tools. On real tasks where recall fails in at least two of three attempts, agents that are not told still succeed in 27\% of runs, against 5\% on the fictional copies of the same tasks. Some of them see that the wrong value does not fit and check it with the backup.
\item
\textbf{Told, agents recover even when memory cannot help.} A flag wins back most of the lost success in ALFWorld, in search and in both versions of ToolHop. A note that only points to the backup helps on real tasks and almost not at all on the fictional copy, where agents that get the right value from the backup mostly keep the wrong one. In ToolMaze~\cite{zhu2026when}, a fourth setting, a flag wins back most of the loss when a retry works, but little when the agent must take another route. A false alarm is a flag attached to a correct output. With the named backup, false alarms without a fix cost two of six models over 40 points on fictional ToolHop.
\end{itemize}

\section{Related Work}

Table~\ref{tab:related} compares the closest work with ours.

\begin{table}[!htbp]
\caption{Closest prior work. Silent: the wrong value comes in the tool's normal format (in part: for some fault types
only). Multi-step: the agent calls tools over several steps (in part: in some tasks). Flag: a message that marks a
result as wrong is tested (in part: a general instruction to distrust tools, or a message that names no result).
False alarm: success is measured when the message or check comes on a correct result (in part: only the cost of a
distrust instruction, or clean success with the check). Memory split: results are split by what the model answers
without tools (in part: in one appendix analysis). Fictional: the same tasks run with invented entities. \yes{} yes,
\partly{} in part, \no{} no.}
\label{tab:related}
\footnotesize
\begin{tabular*}{\textwidth}{@{\extracolsep{\fill}}lcccccc@{}}
\toprule
Work & Silent & Multi-step & Flag & False alarm & Memory split & Fictional \\
\midrule
ToolBench-X~\cite{tian2026beyond} & \partly & \yes & \partly & \no & \no & \no \\
ToolMaze~\cite{zhu2026when} & \partly & \yes & \partly & \no & \no & \no \\
Loud Failures, Quiet Failures~\cite{kraishan2026loud} & \partly & \yes & \partly & \partly & \no & \no \\
RITE~\cite{zhang2026rite} & \yes & \yes & \partly & \no & \no & \no \\
Outcome Monitors~\cite{panthi2026outcome} & \yes & \yes & \yes & \yes & \no & \no \\
Dip et al.~\cite{dip2026invariant} & \yes & \yes & \yes & \partly & \no & \no \\
Vasudev et al.~\cite{vasudev2026accurate} & \no & \yes & \partly & \yes & \no & \no \\
Don't Blindly Trust It~\cite{zhang2026dont} & \yes & \yes & \partly & \no & \partly & \no \\
Agents' Overreliance~\cite{yang2026agents} & \yes & \partly & \partly & \partly & \yes & \no \\
MemToC~\cite{varlamov2026memtoc} & \yes & \no & \partly & \partly & \yes & \no \\
MemoReason~\cite{tighidet2026memoreason} & \no & \no & \no & \no & \no & \yes \\
\midrule
This paper & \yes & \yes & \yes & \yes & \yes & \yes \\
\bottomrule
\end{tabular*}
\end{table}

\subsection{Silent tool failures}

Most benchmarks of tool failure inject failures that show in the tool's return. ToolBench-X adds five hazards to tool
environments, among them timeouts, rejected arguments and changed output formats~\cite{tian2026beyond}. In Hell or
High Water, functions become unavailable during a task, and agents ``struggle to formulate and execute backup
plans''~\cite{wang2025hell}. ToolMaze injects explicit and implicit faults into graphs of tools that offer alternative
paths~\cite{zhu2026when}, and Bench2Robust builds episodes in which the agent must retry, switch to a fallback tool or
abstain~\cite{chen2026bench2robust}.

A silent failure is harder to handle because the tool returns a wrong value in
the normal format, so nothing in the return marks it. \citet{sun2024tools} framed the detection of such silent errors
in tools. In RITE, silent errors roughly halve task success and are harder than explicit
failures~\cite{zhang2026rite}. \citet{kraishan2026loud} finds that agents treat an explicit error as a problem in
91\% of trials but a wrong value in only 59\%. Agents also use a wrong value when their own reasoning questions it:
across 14 models, they ``still pass the corrupted content to users, rarely warning them of the %
conflict''~\cite{yang2026agents}. \citet{kaynar2026when} find that 6 to 26\% of runs with an injected failure end in a wrong
answer stated as fact.

Memory can enter these counts. \citet{malkani2026silent} removes the evidence from the results of a HotpotQA search tool, and agents still
answer in 33.9\% of episodes. Of these answers, 22.4\% are correct, which the author attributes to memory. Counts of this kind do not show whether a recovery came from a second
route or from what the agent already knew. We separate the two by running the same failures on tasks the agent can and
cannot answer from memory.

\subsection{Telling the agent what went wrong}

Several studies give the agent a message after a failure. In ToolBench-X, a hint after a failed task recovers
``roughly 60 to 80 percent of the lost accuracy'', and the authors conclude that diagnosis is the main
bottleneck~\cite{tian2026beyond}. Its hints also include a retry procedure, and most of its hazards change what the
tool returns. The hint therefore names a fix for a failure the agent could often see. \citet{tyen2024llms} report a similar
split for reasoning: models fail to find mistakes in reasoning traces, but they correct them when given the location.

In an agent loop the location alone can add little.
\citet{ray2026structured} find that after a validator rejects an
action, feedback with the failure's location and the observed value stays near the raw error message, and most of the
gain comes from listing the admissible alternatives. Their agent already knew that its action had failed, and the
location added little to that. \citet{woo2026same} hold the error text fixed and show that where it appears in the
conversation changes what the agent does next. The errors they deliver are explicit. \citet{sethi2026fabrication} study
failures with no route to the value. When the tool returns an error status, no answer is dishonest, but when it returns
success with an unusable value, up to 45\% are. In our earlier work, Outcome Monitors check each tool result against
rules mined from runs on other tasks or taken from public schemas~\cite{panthi2026outcome}. On a violation, they attach
a receipt that names the violated property and the recovery tools. The receipt raised completion in ToolMaze and
$\tau$-bench retail, and in ToolMaze a receipt without the list of tools did no better than none. That study tested a
detector and its message together. Here we measure only what the message does once the failure is found. On a silent failure the
agent does not know that anything went wrong, and the flag tells it that. We separate this claim from the route:
a flag says which value is wrong, a note can point to the backup without saying so, and a flag with a fix does
both.

\subsection{The cost of a wrong message}

A message can also be wrong. \citet{vasudev2026accurate} run a trained critic that predicts which runs will fail and
interrupts them, with no failure injected. On one of three models its interruptions cut success by 26 points by
disrupting runs that would have succeeded, while the other two models lost at most about 4 points. Prompts that make
agents distrust their tools carry a similar cost. In MemToC, an instruction to abstain and flag a doubtful tool return
lowers how often a model follows a correct tool from 88\% to 24\%~\cite{varlamov2026memtoc}. In Agents' Overreliance
on Unreliable Tools, the prompt that lowers adoption of corrupted returns the most also lowers accuracy when the
returns are correct~\cite{yang2026agents}. These messages are general instructions, or they repeat across a run. Our
false alarm is a single message that names one correct result as wrong, and we measure it on the same tasks run clean.

\subsection{Memory against the tool}

Work on knowledge conflicts asks what a model does when a passage contradicts what it learned in training.
\citet{longpre2021entity} find that question-answering models over-rely on memorized information when the passage
disagrees with it. \citet{xie2024adaptive} find that LLMs accept coherent outside evidence that conflicts with their
memory, but show confirmation bias when the evidence partly agrees with it. How much a model knows depends on the
fact. Models struggle with less popular facts~\cite{mallen2023when}, and how well they make up for a missing hop
depends on the entity's popularity and on which hop is missing~\cite{schmid2026fondueqa}.

Three tool-use studies
measure memory against a wrong tool value. MemToC asks single sub-questions from ToolHop, and its models keep a
verified-correct answer from memory against an incorrect tool in only 6.5 to 17.1\% of cases~\cite{varlamov2026memtoc}.
Agents' Overreliance on Unreliable Tools reports an override rate, the adoption of a corrupted return on items the
model answers correctly without the tool~\cite{yang2026agents}. \citet{zhang2026dont} compare a wrong tool value with
no tool feedback at all, and find that wrong values can leave the agent below this fallback to its own knowledge.
MemToC and Agents' Overreliance split questions by what the model answers without tools, and \citet{zhang2026dont} do
so in an appendix analysis of one repair on one model. Questions a model knows may also be easier or
about more popular entities, so the split can mix memory with difficulty. We use a closed-book probe as well, but our
main contrast removes memory from every task at once.

\subsection{Fictional and counterfactual controls}

Another way to separate memory from reading is to change the facts. Cofca pairs Wikipedia-based multi-hop questions
with counterfactual versions and finds a gap between the two, which its authors attribute to
contamination~\cite{wu2024cofca}. MemoReason pairs factual reasoning tasks with structurally identical fictitious
versions, in which real people, companies and dates are replaced by invented ones of the same
type~\cite{tighidet2026memoreason}. Accuracy drops by up to 15.7\% on the fictitious versions, with no tool and nothing
wrong in the input. Our fictional copy of ToolHop (Section~\ref{sec:setup}) applies this pairing to tool failures. We
rewrite ToolHop's tasks into invented names and shifted years, and we inject the same failures into the real and the
fictional version of each task. We found no earlier study that runs the same tool failures on paired real and fictional
copies of one task set.

\section{Setup}
\label{sec:setup}

\subsection{Settings}

We study three settings in which an agent calls tools to finish a task, and report a fourth, ToolMaze, at the end of
this subsection (Table~\ref{tab:settings}).

\paragraph{ToolHop} ToolHop~\cite{ye2025toolhop} asks multi-step questions such as the one in the Introduction. Each
question comes with one tool per step, and each tool is a short Python function, most often a lookup table keyed on
an exact name. The answer of one step is the input of the next, so a wrong value early in the chain reaches the final
answer. We use 100 questions with three to seven steps, drawn at random from the 220 ToolHop examples that pass our
checks and a hand review. In these examples, all tool code passes a safety screen, a correct sequence of calls
reproduces each step's answer, and at least two later steps depend on the step that fails.

\paragraph{ALFWorld} ALFWorld~\cite{shridhar2021alfworld} gives text games set in a house, such as ``heat some apple
and put it in fridge''. The agent acts through a tool that runs one text command and returns what the game prints. We
use ALFWorld's unseen validation games, which are set in rooms that its training games do not use. We keep the 71 of
them in which the room holds more instances of the task's object
than the task needs, because a second instance must be able to replace the first. A planner must also be able to
finish each of these games with any of the instances.

\paragraph{Search} A search agent answers 100 bridge questions from HotpotQA~\cite{yang2018hotpotqa}. A bridge
question needs two facts, and the first fact names the thing that the second fact is about. Each question comes with
the ten paragraphs that HotpotQA gives for it and has an answer of at most four words. One tool searches these paragraphs and
returns the two best matches, and another opens a paragraph by its title.

\paragraph{ToolMaze} The fourth setting, ToolMaze~\cite{zhu2026when}, has faults that show in the tool output.
We use 72 of its tasks, each with a transient fault, for which a retry works, and with a persistent fault, for which only
another route of two or three calls works. This gives 144 cases. The DeepSeek model in these runs is Flash 1214. The results are in %
Table~\ref{tab:app-toolmaze}, and the tasks, messages and scoring in Section~S5 of the supplementary appendix.

\subsection{Backup conditions}

Our backup tool is a second tool that can give the correct output for a failed ToolHop step. We vary how easy the backup is to find and use (Table~\ref{tab:backup-conditions}; tool descriptions in Section~S2 of the supplementary appendix). The backup is in the tool list of every run in its condition, clean runs included, so its presence alone does not signal a failure. We test each condition with its own set of clean runs. A further condition, in which the backup takes three calls, ran on real tasks only and is in the supplementary appendix (Table~S10).

\subsection{Silent failures}
\label{sec:silent}

We make each failure by fault injection: the tool's code returns a corrupted value in place of the true one, in the
tool's usual format.

\paragraph{ToolHop} The failure hits the tool of the first step (the second step in one task). Whenever that tool's
real output holds the step's answer, the agent gets the same output with the answer replaced, at every call. Numbers
are shifted, and years move by 3 to 40. A name or other entity is replaced by the answer to another ToolHop step of
the same kind, such as another person for a question that asks ``who''. To choose it, we take the 25 such answers
whose steps share the most words with this step. Gemma~4 31B, a model we do not test, rates how believable each one
is, and we use the one it rates highest.

ToolHop lookups require exact names. The first lookup returns Magda Szubanski as the star of \textit{Lady in a Cage}, and the next tool looks up the star's birth year. Asked about Magda Szubanski, the real birth-year tool of this task answers ``Information not found.'', and the agent can see that something went wrong. We study the case in which the failure stays silent, so we make later tools agree with the wrong value. The birth-year tool then answers ``1911'' for Magda Szubanski, a wrong year in the normal format. Every later lookup works the same way, so the agent sees a chain of normal-looking results that leads to a wrong final answer. Before any run, we replay a correct sequence of calls with the wrong value for each task and check that no call returns an error or ``Unknown'' and that the final answer is wrong. With the named backup we also run the failure with later tools unchanged, so that they answer ``not found'' for the wrong value. This shows what the silence itself costs (Section~\ref{sec:told}).

\paragraph{ALFWorld} The first instance of the task's object type that the agent picks up is defective. Actions on it
report success with the usual text, but it does not count toward the goal, so only another instance can complete the
task. All text the agent sees comes from the unmodified game, and it matches a clean run that sends the same commands.
No run ends when the goal is reached, because an early end in clean runs alone would give the failure away. The agent
ends each run with a finish tool.

\paragraph{Search} Whenever the search tool returns the paragraph that holds the answer, the answer in it is replaced
by a wrong value of the same kind. Claude Haiku~5.5 proposed each wrong value, and we kept it only if it shares no word
with the answer and appears nowhere in the question or in the other paragraphs. Opening the page by its title returns
the original paragraph.

We say that the wrong value reached the agent in a run if the agent called the failing ToolHop tool with arguments for
which the real tool gives the step's answer, picked up an instance of the task's object in ALFWorld, or got the altered
paragraph from the search tool.

\subsection{Fictional ToolHop}

We build a fictional copy of ToolHop designed to prevent models from relying on memory. In each example, every capitalized word in the question, the steps and the lookup outputs is replaced by an invented word, the same one throughout the example. Common words such as ``The'' remain unchanged, and we combine syllables to create words not in ToolHop or an English word list. We also shift all years in an example by the same offset. The lookup wrapper converts invented inputs back to real inputs, calls the original function, and converts outputs to fictional values. An input that still holds a real name gets ``no record'', so a real name never leads to an invented answer. Tools that compute, such as letter counts or arithmetic on years, run on the invented values, so the later steps and the final answer are recomputed. Tool names and argument names do not change.

We generated fictional versions of 348 of the 995 ToolHop examples. Of these, 198 pass the checks we apply to real tasks. We call real ToolHop and its fictional copy the two worlds. We call a real task and its fictional version matching tasks. Of the 100 real tasks, 86 have matching fictional copies. The next 14 eligible fictional tasks in random order complete the fictional set. For direct comparisons, we use the 86 matching tasks. For overall results, we use all 100 tasks per world. Wrong values come from the values of other fictional examples, drawn at random among those of the same kind with no believability rating.
We also ran 74 of the matching tasks with the same wrong value in both worlds: the real one, passed through the
fictional task's invented names and year offset (Section~S6 of the supplementary appendix). These runs use DeepSeek Flash 1214, %
because DeepSeek had replaced Flash 1017 by then.
Memory gives almost nothing on the fictional copy. Answered with no tools, DeepSeek Flash 1017 and Claude Haiku~5.5
get at most 2 of its 100 questions right, but a third or more of the matching real ones.

The fictional tasks are harder even when nothing fails, so we report clean success next to every result. After the
runs, an audit found defects in 21 fictional tasks. In 11 the lookup does not accept the question's wording, 6 have an
answer with a leading zero, and 4 keep a real title. Our results keep these tasks, so no result depends on which ones the
audit picked. Section~\ref{sec:memory} gives the main comparison without them.

\subsection{Messages}

Table~\ref{tab:messages} gives what the agent receives in each kind of run. A flag is attached to the tool output that
carries the wrong value. It names the tool call and says that this result, and any later result that used it, is
wrong. It names no fix. A flag with a fix adds one sentence that names a second route: the backup tool in ToolHop, the
other instances of the object and where they are in ALFWorld, and the page to open in search. A false alarm is a flag
attached to the same tool's output in a run where that output is correct.

Two notes name the backup tool but do not say that the value is wrong. They test whether a flag helps only because
it sends the agent to a second source. The first, which we call the pointer, calls the backup another source for this information. The check
request says that the result could not be confirmed and asks the agent to call the backup and use the value it
returns. Both ran in ToolHop with the named backup only, and the check request also ran on correct results. A third
note, which says that the backup also returns this information, is reported in Section~S9 of the supplementary appendix.

Our runs come in two sets (Table~\ref{tab:settings}). The sets send the false alarm in different ways, so we report them apart and never pool them. \begin{itemize} \item \textbf{ToolHop with backup conditions}: real and fictional ToolHop in every backup condition. The false alarm is a flag with no fix. With the named backup, it is also sent as a flag with a fix. \item \textbf{All other runs}: ALFWorld, search, ToolMaze and a separate group of real ToolHop runs with the named backup. There were no false alarm runs for ToolMaze. In the other settings the false alarm is a flag with a fix. \end{itemize}
Table~\ref{tab:messages} shows which messages each set has. In ToolHop we check that no message contains the answer to any step.

\subsection{Measures and statistics}

A ToolHop run succeeds if its final answer passes ToolHop's released answer rule. We leave out the rule's extra clause
that also credits a run whose last tool output contains the answer, because that clause depends on the route. An
ALFWorld run succeeds if ALFWorld's own goal check passes with the defective instance not counted. A search run
succeeds on an exact match with the gold answer after HotpotQA's normalization.

The loss is how much success the failure costs an agent that gets no message. It is clean success minus success with
the failure only, in points. The flag share is the part of that loss a flag wins back:
\begin{equation*}
\text{flag share} = \frac{\text{flag} - \text{failure only}}{\text{clean} - \text{failure only}}.
\end{equation*}
A flag share of 1 means the flag restores clean success, and 0 means it does not help. When we pool over models, we
average the numerator and the denominator over models with equal weight. The cost of a false alarm is clean success
minus success with a false alarm, in points. When we say how often agents that are not told succeed, we mean success
in all runs with the failure only.

Intervals are 95\% intervals from resampling tasks with 4,000 draws. Resampling the six ToolHop models as well widens
them, but none of the main ToolHop contrasts reaches zero (Table~S17 of the supplementary appendix). A comparison between real and fictional ToolHop
uses the same resampled tasks in both worlds.

\subsection{Models}

We test eight models from five families: DeepSeek Flash 1017 and DeepSeek-V4-Pro from DeepSeek, Claude Haiku~5.5 %
and Claude Sonnet~5.5 from Anthropic, GPT-6 Luna and GPT-6.1 Sol from OpenAI, MiMo-V2.6-Pro from Xiaomi, and Qwen3.8 %
Max from Alibaba. In DeepSeek Flash 1017, 1017 is DeepSeek's label for the version. Some runs outside ToolHop with backup conditions
used the version that DeepSeek served before it. We call that version DeepSeek Flash
pre-1017 and report it apart
(Table~S12 of the supplementary appendix).

DeepSeek Flash 1017, Claude Haiku~5.5 and MiMo-V2.6-Pro ran every backup condition of ToolHop. Each made three runs per real task and two per %
fictional task, except MiMo with one per fictional task. Claude Sonnet~5.5, GPT-6.1 Sol and Qwen3.8 Max ran with the named backup only, with one or two
runs per task. GPT-6 Luna and DeepSeek-V4-Pro ran only outside this set. Table~S19 of the supplementary appendix lists %
the repeats for every kind of run. Our tables shorten the names to Flash 1017, V4-Pro, Haiku, Sonnet, Luna, Sol, MiMo and Qwen. %

Every model is called through its maker's own endpoint with no fallback to another provider, and we checked the
provider of every reply that came through OpenRouter. The DeepSeek models run with thinking off, so they write no separate reasoning before they reply. GPT-6.1 Sol and Qwen3.8
Max cannot turn reasoning off, so they run at low reasoning effort, and the others use their provider's default
reasoning. In ToolHop, ALFWorld and search,
temperature is left at each provider's default, and each reply may use up to 4,096 tokens (the reply-token limit). A ToolHop run may take 16 model turns, more than
the 9 of ToolHop's released code, which leaves room to redo steps. An ALFWorld run may take 50 actions
and 80 model calls, and a search run 10 steps. Section~S6 of the supplementary appendix lists the model IDs, the
routes, the dates and the number of runs.

\paragraph{Use of AI tools} The authors used Claude (Opus 5.5) to help design the experiments and draw Figure~\ref{fig:main}, and for proofreading, some translation and copyediting. Claude, GPT and Gemini models also gave feedback on the paper and helped close some flaws. The authors take full responsibility for all content, analysis and conclusions in the paper.

\begin{table}[!htbp]
\caption{Settings and tasks, in the two sets of runs. Table~S19 of the supplementary appendix gives the models and repeats.}
\label{tab:settings}
\footnotesize
\begin{tabularx}{\textwidth}{@{}>{\raggedright\arraybackslash}p{2.1cm}>{\raggedright\arraybackslash}p{1.9cm}>{\raggedright\arraybackslash}X>{\raggedright\arraybackslash}X@{}}
\toprule
Setting & Tasks & Corrupted value & Second route to the value \\
\midrule
\multicolumn{4}{@{}l}{\textit{ToolHop with backup conditions}} \\
Real ToolHop & 100 & A value of the same kind from another ToolHop task, or a shifted number or date, in the normal format & A backup tool (Table~\ref{tab:backup-conditions}) \\
Fictional ToolHop & 100 (86 with a matching real task) & As above, in the invented world & A backup tool (Table~\ref{tab:backup-conditions}) \\
\addlinespace
\multicolumn{4}{@{}l}{\textit{All other runs}} \\
Real ToolHop & 100 & As above & A named backup tool \\
ALFWorld & 71 games & A defective object: actions on it report success but do not count & Other objects of the same type in the room \\
Search (HotpotQA) & 100 bridge questions & A retrieved paragraph with one fact replaced & Reading the original page \\
ToolMaze & 144 cases (72 tasks) & Visible faults, transient or persistent & A retry (transient) or another route of two or three calls (persistent) \\
\bottomrule
\end{tabularx}
\end{table}

\begin{table}[!htbp]
\caption{What the agent receives in each kind of run. The example text is from ToolHop, where the tool is
\texttt{f} and its backup is \texttt{f\_backup}. ALFWorld and search use the same structure with other wording. Every message text is in Section~S3 of the
supplementary appendix.}
\label{tab:messages}
\footnotesize
\begin{tabularx}{\textwidth}{@{}>{\raggedright\arraybackslash}p{2.2cm}>{\raggedright\arraybackslash}X>{\raggedright\arraybackslash}p{1.9cm}>{\raggedright\arraybackslash}p{2.0cm}@{}}
\toprule
Run & What the agent receives & \begin{tabular}[b]{@{}l@{}}All other\\runs\end{tabular} & \begin{tabular}[b]{@{}l@{}}ToolHop, backup\\conditions\end{tabular} \\
\midrule
Clean & The true value, no message & Yes & Yes \\
Failure only & The corrupted value, no message & Yes & Yes \\
Flag & The corrupted value, then: ``WARNING from the tool environment: this result is wrong. The value returned by \texttt{f(x)} is incorrect, and any later result that used that value is also wrong.'' %
 & Yes & Yes \\
Flag with a fix & The flag, then: ``\texttt{f\_backup}, called with the same arguments, returns the correct value.'' & Yes & Yes \\
False alarm & The true value, with a message that says it is wrong & As a flag with a fix & As a flag; also as a flag with a fix with the named backup \\
Pointer & ``Note from the tool environment: \texttt{f\_backup}, called with the same arguments, is another source for this information.'' & No & With the failure (named backup) \\
Check request & ``Note from the tool environment: This result could not be confirmed. \texttt{f\_backup}, called with the same arguments, returns this information from another source. Call it and use the value it returns.'' & No & With and without the failure (named backup) \\
Failure, later tools unchanged & The corrupted value, no message; later tools answer as the real tool does for the wrong value, often ``not found'' & No & Named backup \\
\bottomrule
\end{tabularx}
\end{table}

\begin{table}[!htbp]
\caption{Backup conditions in ToolHop: how easy the backup tool is to find and use. Real and Fictional: whether we
ran the condition in that world.}
\label{tab:backup-conditions}
\footnotesize
\begin{tabularx}{\textwidth}{@{}>{\raggedright\arraybackslash}p{2.3cm}>{\raggedright\arraybackslash}Xcc@{}}
\toprule
Backup condition & What the agent has & Real & Fictional \\
\midrule
Named & A backup tool whose name says what it does (\texttt{f\_backup}) & Yes & Yes \\
Hidden & The same backup under a neutral name, among about 20 other tools & Yes & Yes \\
Lookalike & The hidden backup with renamed arguments, plus up to five other tools that take the failed tool's argument names & No & Yes \\
None & No tool gives the right value; only the agent's memory can & Yes & Yes \\
\bottomrule
\end{tabularx}
\end{table}

\section{Recovery With and Without a Flag}
\label{sec:told}

This section asks how much success a message wins back, and how much agents recover with no message.
Figure~\ref{fig:main} and Table~\ref{tab:main} show the main result, and Table~\ref{tab:summary} lists every condition of
the study with its finding. ToolHop results in this section use the named backup.

\begin{table}[!htbp]
\caption{Summary of conditions and findings. Numbers are task success (\%) on real and fictional ToolHop, pooled
over Flash 1017, Haiku and MiMo. The backup is the named one unless the row says otherwise. A dash marks a condition
we did not run or do not pool. Section: where the paper reports the result.}
\label{tab:summary}
\footnotesize
\setlength{\tabcolsep}{4pt}
\begin{tabularx}{\textwidth}{@{}>{\raggedright\arraybackslash}p{4.0cm}rr>{\raggedright\arraybackslash}Xl@{}}
\toprule
Condition & Real & Fictional & Finding & Section \\
\midrule
Clean & 87.6 & 81.5 & The ceiling: success with no failure & \ref{sec:told-none} \\
\addlinespace
\multicolumn{5}{@{}l}{\textit{Failure, no message}} \\
Later tools agree with the wrong value & 44.9 & 5.5 & Agents often recover on real tasks, rarely on the fictional copy & \ref{sec:told-none} \\
\quad No backup & 29.1 & 1.2 & Only memory can supply the value, so recovery is almost all on real tasks & \ref{sec:recall} \\
\quad Model knows the value & 58 & -- & Memory is one source of recovery & \ref{sec:recall} \\
\quad Model does not know it & 28 & -- & Some agents see that the wrong value does not fit & \ref{sec:recall} \\
Later tools unchanged & 71.8 & 59.8 & Agents recover in both worlds once a later tool shows the failure & \ref{sec:told-none} \\
\addlinespace
\multicolumn{5}{@{}l}{\textit{Failure, with a message}} \\
Flag & 84.4 & 70.2 & Wins back most of the loss in both worlds & \ref{sec:told-flag} \\
Flag with a fix & 84.1 & 75.5 & Naming the fix adds most on the fictional copy & \ref{sec:told-notes} \\
Check request & 81.7 & 68.0 & Comes close to the flag & \ref{sec:told-notes} \\
Pointer & 62.5 & 7.5 & Helps on real tasks alone & \ref{sec:told-notes} \\
\addlinespace
\multicolumn{5}{@{}l}{\textit{Failure, flag, other backups}} \\
Hidden & 83.2 & 64.3 & Costs the flag little & \ref{sec:backup-results} \\
Lookalike & -- & 56.7 & Weakens recovery & \ref{sec:backup-results} \\
None & 53.4 & 1.0 & A flag helps only where memory can supply the value & \ref{sec:backup-results} \\
\addlinespace
\multicolumn{5}{@{}l}{\textit{Correct result, with a message}} \\
False alarm & 80.3 & 50.3 & Costs two of six models over 40 points on the fictional copy & \ref{sec:false-alarm} \\
False alarm that names the fix & 86.3 & 78.3 & Costs little & \ref{sec:false-alarm} \\
\addlinespace
\multicolumn{5}{@{}l}{\textit{Other settings}} \\
ALFWorld and search, flag & -- & -- & Wins back most of the loss & \ref{sec:told-flag} \\
ToolMaze, flag & -- & -- & Wins back most of the loss if a retry works, little if the agent must take another route & \ref{sec:toolmaze} \\
\bottomrule
\end{tabularx}
\end{table}

\subsection{Not told, agents recover when they know better or a later step shows the failure}
\label{sec:told-none}

With no message, how often agents recover depends on what they can know (Table~\ref{tab:main}, Failure only). In ALFWorld,
pooled over four models, they succeed in 1.9\% of runs. This is partly by design, because the defective object answers
every action with the usual text and nothing in the game shows the defect. In search, pooled over five models, they
succeed in 19.8\%.

We see a large difference between real and fictional ToolHop when the failure stays silent. We first pool Flash 1017, Haiku and MiMo over all 100 tasks of each world, as in Table~\ref{tab:main}. Agents succeed in 44.9\% of runs on real ToolHop, but in 5.5\% on the fictional copy. The fictional copy is also harder in clean runs (81.5\% against 87.6\%), but that gap is far smaller than the gap with the failure.

Sonnet, Sol and Qwen show the same split, with 48 to 63\% on real tasks and at most 9\% on the fictional copy
(Table~\ref{tab:newer}). With all six models pooled the gap is 44 points, with an interval from 34 to 54 when we resample models as well as
tasks (Table~S17 of the supplementary appendix).

In either world, one backup call could have provided the correct value. Agents seldom make that call. Pooled over six models, agents with no message repeat the failed call on the backup in 8\% of fictional runs and in 25\% of real runs. Of the runs that do, 89\% succeed on real tasks but only 22\% of the 49 on the fictional copy. Thus, getting the right value does not necessarily lead to the right answer.

This split needs the failure to stay silent. If the lookup is not changed, it may simply reply ``Unknown'' or ``not found'' if the name is wrong. For Flash 1017, Haiku and MiMo, agents with no message then succeed in 71.8\% of real and 59.8\% of fictional runs. The gap between the worlds falls from 39 points to 12, close to the 6-point gap between clean runs. Memory matters most when nothing else looks wrong.

\subsection{A flag wins back most of the loss}
\label{sec:told-flag}

The flag recovers most of the success lost when memory is of little help. On fictional ToolHop with the named backup, success drops from 81.5\% clean to 5.5\% with failure only. The flag raises success to 70.2\%, recovering 85\% of the loss (Table~\ref{tab:main}). Agents that get a flag find a second route to the value in ALFWorld, in search and in both versions of ToolHop. Claude Sonnet~5.5, GPT-6.1 Sol and Qwen3.8 Max win back 0.96 to 1.04 of the loss in both worlds of ToolHop (Table~\ref{tab:newer}).

By a monitor we mean a system that checks tool results and sends a flag when it finds a wrong one. Our flag is always
correct and names the call that failed, so these shares show what an agent can do with a perfect monitor. ToolMaze, which we ran on 144 cases with four models, is the exception and marks the boundary of this result
(Section~\ref{sec:toolmaze}).

\subsection{Other messages}
\label{sec:told-notes}

The check request comes close to the flag (Table~\ref{tab:notes}). Across Flash 1017, Haiku and MiMo, the check request restores 0.86 and 0.82 of the real and fictional loss, respectively. Claude Haiku 5.5 recovers only about half in each world.

The pointer, which says only that the backup is another source, helps on real tasks alone. It wins back 0.41 of the
loss there and 0.03 on the fictional copy, where agents succeed in 7.5\% of runs against 70.2\% with the flag. A correct
backup is therefore not enough by itself. All six models show this split, and on the fictional copy only GPT-6.1 Sol wins
back more than 0.08 (Table~S3 of the supplementary appendix).

What the flag and the check request share is that they tell the agent which value to doubt. The check request also directs the use of the backup, so this experiment does not isolate the role of doubt.

Naming the fix matters most where memory cannot help. On the fictional copy a flag with a fix wins back 0.92 of the
loss, against 0.85 for the flag alone. On real tasks the two are about equal. The gain is not the same for every model, and Claude Haiku~5.5 loses 7
points on the fictional copy when the flag names the fix (Table~S14 of the supplementary appendix).

\begin{table}[!htbp]
\caption{Told against not told: task success (\%), pooled over models with equal weight. A flag wins back most of
the loss in every setting except ToolMaze. Flag share = (flag $-$ failure only) / (clean $-$ failure only).
ToolHop rows use the named backup. Real ToolHop runs with the messages of ALFWorld and search are in
Table~S12 of the supplementary appendix.}
\label{tab:main}
\footnotesize
\setlength{\tabcolsep}{4pt}
\begin{tabular*}{\textwidth}{@{\extracolsep{\fill}}llrrrl@{}}
\toprule
Setting & Models & Clean & \begin{tabular}[b]{@{}c@{}}Failure\\only\end{tabular} & Flag & Flag share \\
\midrule
ALFWorld & 4 & 84.0 & 1.9 & 77.3 & 0.92 \\
Fictional ToolHop & 3 & 81.5 & 5.5 & 70.2 & 0.85 \\
Search & 5 & 58.6 & 19.8 & 57.4 & 0.97 \\
Real ToolHop & 3 & 87.6 & 44.9 & 84.4 & 0.93 \\
\midrule
ToolMaze & 4 & 97.2 & 43.9 & 59.4 & 0.29 \\
\bottomrule
\end{tabular*}
\end{table}

\begin{table}[!htbp]
\caption{Claude Sonnet~5.5, GPT-6.1 Sol and Qwen3.8 Max on ToolHop with the named backup: task success in \%, all 100 tasks of each world. Columns as in Table~\ref{tab:main}. A flag share above 1
means success with the flag was higher than clean success.}
\label{tab:newer}
\footnotesize
\setlength{\tabcolsep}{4pt}
\begin{tabular*}{\textwidth}{@{\extracolsep{\fill}}llrrrr@{}}
\toprule
Model & World & Clean & \begin{tabular}[b]{@{}c@{}}Failure\\only\end{tabular} & Flag & Flag share \\
\midrule
Sonnet & Real & 91.0 & 63.0 & 92.0 & 1.04 \\
 & Fictional & 88.0 & 5.0 & 87.0 & 0.99 \\
Sol & Real & 99.0 & 48.0 & 99.0 & 1.00 \\
 & Fictional & 78.5 & 7.0 & 77.5 & 0.99 \\
Qwen & Real & 87.0 & 56.0 & 86.0 & 0.97 \\
 & Fictional & 84.0 & 9.0 & 81.0 & 0.96 \\
\bottomrule
\end{tabular*}
\end{table}

\begin{table}[!htbp]
\caption{Messages in ToolHop with the named backup, pooled over Flash 1017, Haiku and MiMo, all 100 tasks of each
world. Share: the part of the loss the message wins back, with 95\% intervals. Cost: clean success minus success when the same message comes on a correct result, in points. A dash
marks a message we did not send on correct results.}
\label{tab:notes}
\footnotesize
\begin{tabular*}{\textwidth}{@{\extracolsep{\fill}}lllrr@{}}
\toprule
 & \multicolumn{2}{c}{Share won back} & \multicolumn{2}{c}{Cost on a correct result} \\
\cmidrule(lr){2-3}\cmidrule(l){4-5}
Message & Real & Fictional & Real & Fictional \\
\midrule
Flag & 0.93 (0.87 to 0.98) & 0.85 (0.80 to 0.91) & 7.2 & 31.2 \\
Flag with a fix & 0.92 (0.87 to 0.97) & 0.92 (0.88 to 0.97) & 1.2 & 3.2 \\
Check request & 0.86 (0.80 to 0.92) & 0.82 (0.77 to 0.87) & 0.9 & 1.3 \\
Pointer & 0.41 (0.32 to 0.51) & 0.03 ($-0.01$ to 0.06) & -- & -- \\
\bottomrule
\end{tabular*}
\end{table}

\section{Memory as a Second Source}
\label{sec:memory}

This section asks where the extra recovery on real tasks comes from. We compare matching tasks in the two worlds, split
the real tasks by whether the model knows the value that failed, and repeat the split in search.

\subsection{Real against fictional tasks}

On the 86 tasks that exist in both worlds, the same failure costs 77 points on the fictional copies and 44 on the real
tasks with the named backup (Table~\ref{tab:memory}). These numbers use the 86 matching tasks, so they differ slightly
from those on all 100 tasks of each world in Section~\ref{sec:told}. The difference of 33 points has a 95\% interval from 26 to 41, so a
study that used only the real tasks would measure a loss little more than half as large as the loss on the fictional
copy. The difference holds with the hidden backup and with no backup.

The two worlds differ in more than memory, and the lower part of Table~\ref{tab:memory} checks the differences we could test. Wrong values were chosen differently: believable ones on real tasks, random ones on the fictional copy. We ran a separate test in which we translated the real wrong value into fictional names and years on 74 matching tasks. Even on this subset, the large real advantage persists without a message. A flag still wins back most of the loss in both worlds there. The fictional copy is also harder in clean runs. On tasks that the model solved in every clean run in both worlds, the lead is still 43 points.

The defective fictional tasks do not explain the difference either. Without the 21 tasks, clean success is close in the
two worlds, 96.6\% on real tasks and 93.5\% on the fictional copies. The extra loss on the fictional copies grows from 33
to 38 points, with an interval from 30 to 46 (Table~S16 of the supplementary appendix).

Leaving later tools unchanged is a further test, because the two worlds still differ in all these ways. On the matching
tasks the lead then falls to 13 points, against 7 in clean runs, so most of it appears only when nothing shows the
failure. These checks do not isolate memory fully. A real wrong value can clash with what the model knows about the
question, which is memory too but not recall of the value (Section~\ref{sec:recall}). Invented names also look less
natural than real ones.

Later tools that agree with a wrong value also occur in real tool servers, because one piece of code often serves
several tools. In Stripe's agent toolkit, a missing user email made the code that finds the current customer take the
first customer in the account. Every paid tool called that code, so checkout could open for the wrong
customer~\cite{okamoto2025unintended}. In a Google Calendar server, all-day events came back one day early in a time
zone seven hours behind UTC. The tools that get, list and search events all formatted dates with the same code, so
they all gave the same wrong date~\cite{gnat2025allday}.

Making later tools agree adds one more difference. A later lookup on the wrong value then returns a made-up fact about
a real entity, as in the example of Section~\ref{sec:silent}. Agents almost never caught a failure this way. With the named backup, 312 real runs of Flash 1017,
Haiku and MiMo succeeded after the wrong value reached an agent with no message. In only 4 of them does the agent name
a made-up fact as its reason for doubt (Section~S7 of the supplementary appendix).

\subsection{Recall of the true value}
\label{sec:recall}

The most direct evidence of recall comes from runs with no backup. No tool returns the true value there, so only memory can supply it. Across all tasks, agents that receive no message still succeed in 29\% of real runs versus 1\% of fictional runs (Flash 1017, Haiku and MiMo, Table~\ref{tab:summary}).

To find out what each model knows, we asked it for the failed step's value with no tools, three times per task. We count a task as known if at least two of the three answers are right. The three models know between 49 and 64 of the 100 real tasks. Failing to pass the threshold does not necessarily imply a complete lack of knowledge.

Knowing the value helps (Table~\ref{tab:probe}). With no backup, agents that are not told succeed on 45\% of the tasks
whose value they know and on 11\% of the others. With the named backup the split is 58\% against 28\%. Known tasks may
also be easier, but the fictional copies suggest that this matters little. In clean runs, agents succeed on 84\% of the
copies of known tasks and on 80\% of the copies of the others. Our claim about memory rests on the fictional copy, which
removes memory from every task. In search, the split is weaker. Agents that are not told succeed on 21.9\% of the questions the model
answers with no tools and on 15.9\% of the others (Table~\ref{tab:probe}). This label asks about the whole question
and not the step that failed, so we cannot tell whether memory matters less in search or the label measures it less
well.

Recall is not the only route, however. With the named backup, matching tasks whose value the model does not know still
succeed in 27\% of real runs, against 5\% on the fictional copies of the same tasks. A split by what the model knows, as in
earlier studies~\cite{varlamov2026memtoc,yang2026agents}, can therefore leave part of memory's help in the result. Most of these real successes come
after the agent called the backup with no message pointing to it. In one such run, the agent judged that the Albanian
Fascist Party ``looks doubtful for a Sri Lankan name'' and checked it. This example shows the route, and we did not
measure how often agents take it.
So memory helps in two ways: the agent may recall the true value, or it may see that the wrong value does not fit the
task.

The second way depends on how wrong values are chosen, because a value that fits the question is harder to notice. On
the 26 real tasks whose wrong value was rated as fully believable, agents with no message succeed in 27.4\% of the runs
in which the wrong value reached them, against 47.5\% on the other tasks (pooled over six models). On the fictional copy
every value is invented, and nothing clashes. Knowing the value also changes how often the agent checks. On known tasks,
unprompted backup calls rise from 16\% of clean runs to 49\% of runs after the wrong value. On the other tasks they rise
only from 31\% to 37\% (Table~S6 of the supplementary appendix).

\subsection{When the two tools disagree}

The pointer shows what an agent does with a second source. We take the runs in which the agent called the backup after the wrong value and the backup returned the right value. On real ToolHop, 89\% of these pointer runs succeed. On the fictional copy only 12\% do, and nearly two thirds end with the answer that the wrong value leads to. We read all 120 fictional runs that ended this way. In 87 the agent wrote that the two tools disagree, and in 71 it kept the first tool's value because that was the primary tool. One agent wrote: ``There's no clear tiebreaker, but the primary tool is the authoritative source.''

The pointer says only that the backup is another source, and the backup's description calls it a copy of the same data, so keeping the primary tool's value and reporting the disagreement are both defensible. We count these runs as failures because each task has one right answer. On real tasks, memory can break the tie. On the fictional copy, success in these runs increases from 12\% with the pointer to 82\% with the check request.

\begin{table}[!htbp]
\caption{Real against fictional ToolHop on the 86 matching tasks, pooled over Flash 1017, Haiku and MiMo. Loss = clean
$-$ failure only, in points. The lower part checks the gap in success with no message on subsets of the tasks, the same
ones in both worlds. $^\dagger$Separate runs on 74 of the matching tasks, with the same wrong value in both worlds,
two runs per task for each model, and Flash 1214 in place of Flash 1017. Intervals are 95\% intervals from resampling tasks, the same resample in both worlds.}
\label{tab:memory}
\footnotesize
\begin{tabular*}{\textwidth}{@{\extracolsep{\fill}}llrrl@{}}
\toprule
Measure & Backup condition & Real & Fictional & Fictional $-$ real \\
\midrule
Clean success (\%) & Named & 89.8 & 82.8 & $-7.0$ ($-13.7$ to $-0.8$) \\
 & Hidden & 91.1 & 79.1 & $-12.0$ \\
 & None & 89.9 & 80.4 & $-9.5$ \\
\addlinespace
Loss (points) & Named & 44.2 & 77.3 & $+33.1$ ($+25.5$ to $+40.6$) \\
 & Hidden & 40.3 & 70.7 & $+30.4$ ($+22.5$ to $+38.8$) \\
 & None & 59.7 & 79.1 & $+19.4$ ($+11.4$ to $+27.1$) \\
\midrule
\multicolumn{5}{@{}l}{\textit{Success with the failure and no message (\%)}} \\
All matching tasks & Named & 45.6 & 5.4 & $-40.2$ ($-47.1$ to $-33.9$) \\
Without the 21 defective tasks & Named & 47.7 & 6.8 & $-40.9$ ($-48.5$ to $-33.4$) \\
Same wrong value in both worlds$^\dagger$ & Named & 49.1 & 4.7 & $-44.4$ ($-51.4$ to $-37.8$) \\
Every clean run correct in both worlds & Named & 49.3 & 6.0 & $-43.3$ ($-51.1$ to $-35.7$) \\
Model does not know the value & Named & 26.7 & 5.4 & $-21.2$ ($-27.8$ to $-15.0$) \\
No backup & None & 30.2 & 1.4 & $-28.9$ ($-36.1$ to $-22.0$) \\
Later tools unchanged & Named & 74.2 & 61.2 & $-13.0$ ($-20.9$ to $-5.4$) \\
\bottomrule
\end{tabular*}
\end{table}

\begin{table}[!htbp]
\caption{Success with the failure only (\%), split by whether the model knows the value. In ToolHop, pooled over Flash 1017, Haiku and MiMo, a model knows the
value if it gives the failed step's value with no tools in at least 2 of 3 tries (164 known and 136 not known
model-task pairs). Fictional: the matching fictional tasks. In search, for Flash 1017, Haiku and Luna, a
model knows the answer if it answers the whole question with no tools (128 of 292 pairs, one repeat). Known $-$ not
known there is $+6.0$ points ($-3.1$ to $+15.4$).}
\label{tab:probe}
\footnotesize
\begin{tabular*}{\textwidth}{@{\extracolsep{\fill}}llrrr@{}}
\toprule
Setting & Backup & Known & \begin{tabular}[b]{@{}c@{}}Not\\known\end{tabular} & Fictional \\
\midrule
Real ToolHop & Named & 58 & 28 & 5 \\
 & None & 45 & 11 & 1 \\
\addlinespace
Search & -- & 21.9 & 15.9 & -- \\
\bottomrule
\end{tabular*}
\end{table}

\section{When a Flag Is Not Enough}
\label{sec:break}

We now make the backup harder to find, take it away, and look at
ToolMaze. The supplementary appendix has two further checks. The flag keeps working when the backup takes three calls, with a share of 0.91 on real tasks, and
a flag with a fix keeps working up to four turns late, as long as the agent has turns left (Tables~S10 and~S13).

\subsection{Backup conditions}
\label{sec:backup-results}

A hidden backup costs the flag little (Table~\ref{tab:backup-results}). On real ToolHop the flag share is 0.93 with the
named backup and 0.88 with the hidden one. The difference of 0.05 has an interval from $-0.03$ to 0.13. Memory could make up for a hidden
backup on real tasks, but the fictional copy removes that help, and the share there is still 0.81 against 0.85.

Recovery weakens when other tools look like the backup. In the lookalike condition, the flag share on the fictional copy falls to 0.72. That is 0.13 below the named
backup, with an interval from 0.05 to 0.21. The drop comes mostly from Claude Haiku~5.5, whose flag share falls from
0.90 to 0.60. When the flag also names the backup tool, the share in this condition is 0.88.

With no backup, a correct flag helps only where memory can supply the value. On real ToolHop it wins back 0.41 of the
loss, likely because the agent can redo the flagged step from what it knows. On the fictional copy it wins back
nothing, which follows from the design: no tool and no memory can give the value there. The models then fail in
different ways. Most often, Claude Haiku~5.5 says it cannot answer, DeepSeek Flash 1017 gives a wrong answer and MiMo-V2.6-Pro gives no %
answer (Table~S20 of the supplementary appendix).

\subsection{ToolMaze}
\label{sec:toolmaze}

ToolMaze~\cite{zhu2026when} is the one setting with a second route in which a flag wins back little. Pooled over four
models, the flag wins back 0.29 of the loss, with an interval from 0.22 to 0.36 (Table~\ref{tab:app-toolmaze}). No
model wins back more than 0.33.

The result depends on whether a retry works. Half of the 144 cases have a transient fault, and calling the same tool
again returns the true output. The flag wins back 0.73 of the loss there. The other half have a persistent fault, and
only the other route gives the true value. The flag wins back 0.09 there. After a flag on a persistent fault, agents
call the same tool again in 83\% of runs. They call a tool of the other route in 41\%, about as often as with no message (43\%).

A flag with a fix names the other route. Agents then call it in 81\% of runs where they encounter a persistent fault. On persistent faults, the JSON flag with a fix achieves 69.1\% success, compared to 26.0\% for the JSON flag without the route, and 30.2\% for the plain sentence flag. The gain differs by model. Over all cases, DeepSeek Flash 1214 and MiMo-V2.6-Pro come within 4 points of clean, but Claude Haiku~5.5 stays 42 points below it.%

We cannot say what makes ToolMaze harder. Its faults show in the tool output, but they do so in both halves, so this
cannot explain the difference between them. Persistence alone does not explain it either, because ToolHop's failures
also repeat on every call and the flag works there. The route back takes two or three calls in ToolMaze and one call
with ToolHop's named backup, but we did not vary its length in ToolMaze.

\begin{table}[!htbp]
\caption{Share of the loss won back, by backup condition, pooled over Flash 1017, Haiku and MiMo, all 100 tasks of
each world. Loss in points. Flag and Fix: the share won back by the flag and the flag with a fix. A dash marks a
condition we did not run in that world, or a message we did not send with no backup.}
\label{tab:backup-results}
\footnotesize
\setlength{\tabcolsep}{4pt}
\begin{tabular*}{\textwidth}{@{\extracolsep{\fill}}lrllrll@{}}
\toprule
 & \multicolumn{3}{c}{Real ToolHop} & \multicolumn{3}{c}{Fictional ToolHop} \\
\cmidrule(lr){2-4}\cmidrule(l){5-7}
Backup & Loss & Flag & Fix & Loss & Flag & Fix \\
\midrule
Named & 42.7 & 0.93 & 0.92 & 76.0 & 0.85 & 0.92 \\
Hidden & 38.1 & 0.88 & 0.90 & 70.0 & 0.81 & 0.98 \\
Lookalike & -- & -- & -- & 68.7 & 0.72 & 0.88 \\
None & 58.8 & 0.41 & -- & 77.8 & 0.00 & -- \\
\bottomrule
\end{tabular*}
\end{table}

\begin{table}[!htbp]
\caption{ToolMaze, where the flag was not enough: task success (\%) on 144 cases, with one run per case. The flag is the
sentence of Table~\ref{tab:messages}. The JSON flag gives the same warning as a structured record. The flag with a fix %
names the full route. Flag share is for the sentence, with 95\% intervals from resampling tasks. The lower part pools the four models.}
\label{tab:app-toolmaze}
\footnotesize
\begin{tabular*}{\textwidth}{@{\extracolsep{\fill}}lrrrrrl@{}}
\toprule
 & Clean & Failure only & Flag & JSON flag & Flag with a fix & Flag share \\
\midrule
Flash 1214 & 97.9 & 63.2 & 70.8 & 68.8 & 96.5 & 0.22 (0.07 to 0.37) \\
Luna & 97.2 & 26.4 & 47.2 & 31.2 & 75.0 & 0.29 (0.19 to 0.39) \\
Haiku & 94.4 & 32.6 & 50.7 & 40.3 & 52.1 & 0.29 (0.19 to 0.38) \\
MiMo & 99.3 & 53.5 & 68.8 & 61.8 & 95.8 & 0.33 (0.20 to 0.46) \\
\midrule
All cases & 97.2 & 43.9 & 59.4 & 50.5 & 79.9 & 0.29 (0.22 to 0.36) \\
\quad Transient fault & 97.2 & 64.6 & 88.5 & 75.0 & 90.6 & 0.73 (0.60 to 0.84) \\
\quad Persistent fault & 97.2 & 23.3 & 30.2 & 26.0 & 69.1 & 0.09 (0.01 to 0.17) \\
\bottomrule
\end{tabular*}
\end{table}

\section{The Cost of a False Alarm}
\label{sec:false-alarm}

The cost of the false alarm varies according to the model. With the named backup, a false alarm costs four of our six models between 3 and 12 points on real tasks and between 6 and 16 on the fictional copy (Table~\ref{tab:false-alarm}). Two models are the exception. For Claude Haiku~5.5 and MiMo-V2.6-Pro, a false alarm costs 41.5 and 46 points on the fictional copy, several times their cost on the real tasks.%

The two models fail in different ways (Table~S20 of the supplementary appendix). After a false alarm on the fictional copy, Haiku says it cannot
answer in 54\% of its runs, and MiMo gives no answer in 58\%, mostly because it reaches the reply-token limit. We do not
know why the cost is so much larger on the fictional copy. On real tasks the agent may weigh the flag against what it knows, but our runs do not
test this.

A false alarm that names the fix costs little. In ToolHop with the named backup it costs 1.2 points on real tasks and
3.2 on the fictional copy (Table~\ref{tab:notes}). The backup then returns the same correct value, and the agent goes
on. Our backup is always right, so a fix that can itself be wrong would likely cost more. In the separate runs of
ALFWorld, search and real ToolHop, a false alarm of this kind changes success by between $-7.0$ and $+3.9$ points (Table~S15 of the
supplementary appendix).

\begin{table}[!htbp]
\caption{Cost of a false alarm in ToolHop with the named backup: clean success minus success with a false alarm, in
points, all 100 tasks of each world. The false alarm is the flag, with no fix, on a correct result. Pooled is over Flash 1017, Haiku and MiMo
with equal weight. Tables~S10 and~S11 of the
supplementary appendix give the other backup conditions.}
\label{tab:false-alarm}
\footnotesize
\begin{tabular*}{\textwidth}{@{\extracolsep{\fill}}lrrrrrrr@{}}
\toprule
World & Pooled & Flash 1017 & Haiku & MiMo & Sonnet & Sol & Qwen \\
\midrule
Real & 7.2 & 3.0 & 7.7 & 11.0 & 4.0 & 12.0 & 7.0 \\
\addlinespace
Fictional & 31.2 & 6.0 & 41.5 & 46.0 & 9.0 & 16.0 & 10.0 \\
\bottomrule
\end{tabular*}
\end{table}

\section{Discussion}

\subsection{Testing recovery}

Measured on public facts alone, much of the recovery we see would be credited to the agent when it reflects what the
model already knows. A test of the agent's own recovery needs tasks whose values the model cannot recall, and fictional
copies are one way to build them. It should also say whether later steps expose the failure and what the agent was told,
because both change the result. On the same failures, our messages win back anything from none of the loss to nearly all
of it.

Our flags win back most of the loss, but a recent study finds that a warning helps little. \citet{dip2026invariant} %
inject silent failures into a catalog service that returns only a count. A warning from their consistency check %
leaves 70.1\% of answers wrong, and a warning that also names the recovery tools leaves 37.2\%. In their setting the %
fault repeats on every call, so the right count can be rebuilt only through other queries, as with ToolMaze's persistent faults, where our flag
also failed. In both, calling the same tool again does not help, and the agent must find another way to the value. This is not enough
to explain the result, because a flag works in ToolHop, where the failure also repeats on every call. Their models and messages
also differ from ours.

On real ToolHop, trusting memory over the tool counts as recovery only because we know that the tool is wrong. Some tools
serve private or recent data that no model saw in training, such as an organization's own records or facts that changed
after training. With such a tool, memory cannot catch a wrong value, and an agent that trusts its memory over the tool
would also replace a correct value with a wrong one. Fictional tasks come closer to these tools, since only the tools
hold the value there. We did not test tools of this kind.

\subsection{What builders can do now}

The agent needs a reliable backup and a reason to doubt the result. On average, naming the fix reduces the false alarm cost with a reliable backup. The cost of a false alarm should be measured on the model a team deploys before flags are turned on. We ran no monitor, and a real one has to win back more on failed tasks than its false alarms lose on the others. Section~S9 of the supplementary appendix gives this as a break-even ratio for our runs. An explicit ``not found'' result for unknown inputs may reveal errors without a monitor. The step limit should allow agents to redo work.

\section{Limitations}

The injected failures identify the precise call to mark, and the correct flags on failures measure recovery under ideal detection. A monitor in use would miss some failures and could point to the wrong call, so it would likely win back less than the flag shares we report. We also measure a false alarm as one message at one place in a run. A monitor that raises several false alarms in a run may cost more.

Our main ToolHop runs make later tools agree with the wrong value. Real tool servers do this when one piece of code serves several tools (Section~\ref{sec:memory}), but we do not know how often. With later tools unchanged, most of the gap between the real and the fictional tasks disappears, so our memory result applies to failures that stay silent. Only ToolHop has both a real and a fictional version, the backup conditions and the false alarm with no fix. Part of the gap between the two worlds may come from the invented names, which look less natural than real ones. The audit that found 21 defective fictional tasks chose them after seeing the pass rates, so we leave them out only as a check. In ALFWorld, recovery without a message is near zero partly by construction, because the defective object looks like any other. In search, the split by whether the model knows the answer rests on one repeat, and its interval includes zero.

Each note has one wording, and the pointer and the check request ran only in ToolHop with the named backup. A flag that only says a result may be wrong is
untested. The new messages ran on later days than their baselines. For Claude Haiku~5.5 and DeepSeek Flash 1017 we %
repeated the baseline runs on the day of the new runs. Two of the 12 differences have intervals that exclude zero
(Table~S18 of the supplementary appendix). The larger one lowers Haiku's flag share on the fictional copy from 0.90 to 0.78.
ToolMaze ran with one repeat per case.

The models do not reason in the same way. The DeepSeek models run with thinking off, GPT-6.1 Sol and Qwen3.8 Max at
low reasoning effort, and the others at their provider's default, so some differences between models may come from
these settings. Claude Sonnet~5.5, GPT-6.1 Sol and Qwen3.8 Max ran with the named backup only (Sonnet and Qwen with one repeat), and we do
not know whether a hidden backup or no backup affects them as it affects the other models.
Every ToolHop reply is capped at 4,096 tokens, and MiMo-V2.6-Pro often reaches the cap. On the fictional copy, %
42\% of its runs after a false alarm end there, so its false-alarm cost is partly a cost of the cap.

\section{Conclusion}

On real ToolHop, agents that are not told often recover, because they can recall the true value or notice that the wrong one does not fit. On fictional copies of the same tasks, if nothing later exposes the failure, they almost never recover. A test on public facts alone can therefore credit an agent with a recovery that came from the model's memory. Agents can recover without that memory. In ALFWorld, in search and in both versions of ToolHop, a flag that says which result is wrong wins back most of the loss. In ToolMaze a flag wins back little when a retry does not work. For fictional tasks, pointing to a second source rarely helps, and even agents seeing the correct backup value often retain their first answer. A benchmark that measures recovery needs tasks beyond what the model knows, and a report on any monitor should include what its false alarms cost.

\bibliographystyle{ACM-Reference-Format}
\bibliography{references}


\begin{thebibliography}{35}

%%% except for \shownote{} and \showURL{}.  The latter does
%%% not use final punctuation, in order to avoid confusing it with
%%% the Web address.

\ifx \showCODEN    \undefined \def \showCODEN     #1{\unskip}     \fi
\ifx \showISBNx    \undefined \def \showISBNx     #1{\unskip}     \fi
\ifx \showISBNxiii \undefined \def \showISBNxiii  #1{\unskip}     \fi
\ifx \showISSN     \undefined \def \showISSN      #1{\unskip}     \fi
\ifx \showLCCN     \undefined \def \showLCCN      #1{\unskip}     \fi
\ifx \shownote     \undefined \def \shownote      #1{#1}          \fi
\ifx \showarticletitle \undefined \def \showarticletitle #1{#1}   \fi
\ifx \showURL      \undefined \def \showURL       {\relax}        \fi
% invisible to TeX
\providecommand\bibfield[2]{#2}
\providecommand\bibinfo[2]{#2}
\providecommand\natexlab[1]{#1}
\providecommand\showeprint[2][]{arXiv:#2}
\makeatletter
\@ifundefined{NAT@parse@date}{}{\let\NAT@parse@date@orig\NAT@parse@date}
\@ifundefined{NAT@parse@date}{}{\def\NAT@parse@date#1#2#3#4#5#6@@{\NAT@parse@date@orig#1#2#3#4#5#6@@\def\NAT@tempyear{0000}\def\NAT@tempexlab{{?}}\ifx\NAT@year\NAT@tempyear\ifx\NAT@exlab\NAT@tempexlab\def\NAT@date{[n.\,d.]}\else\edef\NAT@date{[n.\,d.]\NAT@exlab}\fi\fi}}
\makeatother

\bibitem[Chen et~al\mbox{.}(2026)]%
        {chen2026bench2robust}
\bibfield{author}{\bibinfo{person}{Chaoran Chen}, \bibinfo{person}{Vy Nguyen},
  \bibinfo{person}{Ziji Zhang}, \bibinfo{person}{Abhinav Gullapalli},
  \bibinfo{person}{Ziyi Wang}, \bibinfo{person}{Yuxuan Lu},
  \bibinfo{person}{Dakuo Wang}, \bibinfo{person}{Jing Huang},
  \bibinfo{person}{Zhou Yu}, {and} \bibinfo{person}{Jin Lai}.}
  \bibinfo{year}{2026}\natexlab{}.
\newblock \bibinfo{title}{{Bench2Robust}: Scenario-Controlled Recovery for
  Tool-Using Agents}.
\newblock
\showeprint[arxiv]{2608.11977}
\urldef\tempurl%
\url{https://arxiv.org/abs/2608.11977}
\showURL{%
\tempurl}
\newblock
\shownote{arXiv preprint. Version 1 was titled ``Retry, Switch, or Abstain?
  Learning Strategy-Aware Tool-Use Policies via Controlled Error Injection''}.


\bibitem[Dip et~al\mbox{.}(2026)]%
        {dip2026invariant}
\bibfield{author}{\bibinfo{person}{Sajib~Acharjee Dip}, \bibinfo{person}{Brian
  Ouyang}, {and} \bibinfo{person}{Lala Motlhabi}.}
  \bibinfo{year}{2026}\natexlab{}.
\newblock \bibinfo{title}{Invariant-Aware Harness Enforcement to Protect {LLM}
  Agents from Silent {API} Failures}.
\newblock
\showeprint[arxiv]{2611.20595}
\urldef\tempurl%
\url{https://arxiv.org/abs/2611.20595}
\showURL{%
\tempurl}
\newblock
\shownote{arXiv preprint}.


\bibitem[Gnat(2025)]%
        {gnat2025allday}
\bibfield{author}{\bibinfo{person}{Nick Gnat}.}
  \bibinfo{year}{2025}\natexlab{}.
\newblock \bibinfo{title}{All-day events display 1 day earlier in non-{UTC}
  timezones}.
\newblock \bibinfo{howpublished}{GitHub issue \#83,
  nspady/google-calendar-mcp}.
\newblock
\urldef\tempurl%
\url{https://github.com/nspady/google-calendar-mcp/issues/83}
\showURL{%
\tempurl}


\bibitem[Kaynar et~al\mbox{.}(2026)]%
        {kaynar2026when}
\bibfield{author}{\bibinfo{person}{G{\"u}n Kaynar}, \bibinfo{person}{Boshen
  Yan}, {and} \bibinfo{person}{Carl Kingsford}.}
  \bibinfo{year}{2026}\natexlab{}.
\newblock \showarticletitle{When Tools Fail, Agents Fabricate: Silent Failure
  and Verification-First Oversight in Tool-Using {LLM} Agents}. In
  \bibinfo{booktitle}{\emph{NeurIPS 2026 Workshop Who Verifies the Agents?
  Toward Reliable Agent Development}}.
\newblock
\urldef\tempurl%
\url{https://openreview.net/forum?id=HLCpv21u07}
\showURL{%
\tempurl}


\bibitem[Kraishan(2026)]%
        {kraishan2026loud}
\bibfield{author}{\bibinfo{person}{Obada Kraishan}.}
  \bibinfo{year}{2026}\natexlab{}.
\newblock \bibinfo{title}{Loud Failures, Quiet Failures: Fault Detection and
  Recovery in Tool-Using Language Model Agents}.
\newblock
\showeprint[arxiv]{2610.10062}
\urldef\tempurl%
\url{https://arxiv.org/abs/2610.10062}
\showURL{%
\tempurl}
\newblock
\shownote{arXiv preprint}.


\bibitem[Longpre et~al\mbox{.}(2021)]%
        {longpre2021entity}
\bibfield{author}{\bibinfo{person}{Shayne Longpre}, \bibinfo{person}{Kartik
  Perisetla}, \bibinfo{person}{Anthony Chen}, \bibinfo{person}{Nikhil Ramesh},
  \bibinfo{person}{Chris DuBois}, {and} \bibinfo{person}{Sameer Singh}.}
  \bibinfo{year}{2021}\natexlab{}.
\newblock \showarticletitle{Entity-Based Knowledge Conflicts in Question
  Answering}. In \bibinfo{booktitle}{\emph{Proceedings of the 2021 Conference
  on Empirical Methods in Natural Language Processing (EMNLP)}}.
\newblock
\showeprint[arxiv]{2109.05052}
\urldef\tempurl%
\url{https://arxiv.org/abs/2109.05052}
\showURL{%
\tempurl}


\bibitem[Malkani(2026)]%
        {malkani2026silent}
\bibfield{author}{\bibinfo{person}{Adnan Malkani}.}
  \bibinfo{year}{2026}\natexlab{}.
\newblock \bibinfo{title}{Silent Failures in Tool-Using {LLM} Agents}.
\newblock
\urldef\tempurl%
\url{https://arxiv.org/abs/2612.26750}
\showURL{%
\tempurl}
\newblock
\shownote{arXiv:2612.26750}.


\bibitem[Mallen et~al\mbox{.}(2023)]%
        {mallen2023when}
\bibfield{author}{\bibinfo{person}{Alex Mallen}, \bibinfo{person}{Akari Asai},
  \bibinfo{person}{Victor Zhong}, \bibinfo{person}{Rajarshi Das},
  \bibinfo{person}{Daniel Khashabi}, {and} \bibinfo{person}{Hannaneh
  Hajishirzi}.} \bibinfo{year}{2023}\natexlab{}.
\newblock \showarticletitle{When Not to Trust Language Models: Investigating
  Effectiveness of Parametric and Non-Parametric Memories}. In
  \bibinfo{booktitle}{\emph{Proceedings of the 61st Annual Meeting of the
  Association for Computational Linguistics (ACL)}}.
\newblock
\showeprint[arxiv]{2212.10511}
\urldef\tempurl%
\url{https://arxiv.org/abs/2212.10511}
\showURL{%
\tempurl}


\bibitem[Okamoto(2025)]%
        {okamoto2025unintended}
\bibfield{author}{\bibinfo{person}{Hidetaka Okamoto}.}
  \bibinfo{year}{2025}\natexlab{}.
\newblock \bibinfo{title}{Unintended Customer Assignment in Checkout Sessions}.
\newblock \bibinfo{howpublished}{GitHub issue \#82, stripe/ai}.
\newblock
\urldef\tempurl%
\url{https://github.com/stripe/ai/issues/82}
\showURL{%
\tempurl}


\bibitem[Panthi and Abdelfattah(2026)]%
        {panthi2026outcome}
\bibfield{author}{\bibinfo{person}{Sugam Panthi} {and} \bibinfo{person}{Rabab
  Abdelfattah}.} \bibinfo{year}{2026}\natexlab{}.
\newblock \bibinfo{title}{Outcome Monitors: Recovery Affordances for Silent
  Tool Failures}.
\newblock
\showeprint[arxiv]{2608.19303}
\urldef\tempurl%
\url{https://arxiv.org/abs/2608.19303}
\showURL{%
\tempurl}
\newblock
\shownote{arXiv preprint}.


\bibitem[Qin et~al\mbox{.}(2023a)]%
        {qin2023tool}
\bibfield{author}{\bibinfo{person}{Yujia Qin}, \bibinfo{person}{Shengding Hu},
  \bibinfo{person}{Yankai Lin}, \bibinfo{person}{Weize Chen},
  \bibinfo{person}{Ning Ding}, \bibinfo{person}{Ganqu Cui},
  \bibinfo{person}{Zheni Zeng}, \bibinfo{person}{Yufei Huang},
  \bibinfo{person}{Chaojun Xiao}, \bibinfo{person}{Chi Han},
  \bibinfo{person}{Yi~Ren Fung}, \bibinfo{person}{Yusheng Su},
  \bibinfo{person}{Huadong Wang}, \bibinfo{person}{Cheng Qian},
  \bibinfo{person}{Runchu Tian}, \bibinfo{person}{Kunlun Zhu},
  \bibinfo{person}{Shihao Liang}, \bibinfo{person}{Xingyu Shen},
  \bibinfo{person}{Bokai Xu}, \bibinfo{person}{Zhen Zhang},
  \bibinfo{person}{Yining Ye}, \bibinfo{person}{Bowen Li},
  \bibinfo{person}{Ziwei Tang}, \bibinfo{person}{Jing Yi},
  \bibinfo{person}{Yuzhang Zhu}, \bibinfo{person}{Zhenning Dai},
  \bibinfo{person}{Lan Yan}, \bibinfo{person}{Xin Cong}, \bibinfo{person}{Yaxi
  Lu}, \bibinfo{person}{Weilin Zhao}, \bibinfo{person}{Yuxiang Huang},
  \bibinfo{person}{Junxi Yan}, \bibinfo{person}{Xu Han}, \bibinfo{person}{Xian
  Sun}, \bibinfo{person}{Dahai Li}, \bibinfo{person}{Jason Phang},
  \bibinfo{person}{Cheng Yang}, \bibinfo{person}{Tongshuang Wu},
  \bibinfo{person}{Heng Ji}, \bibinfo{person}{Zhiyuan Liu}, {and}
  \bibinfo{person}{Maosong Sun}.} \bibinfo{year}{2023}\natexlab{a}.
\newblock \bibinfo{title}{Tool Learning with Foundation Models}.
\newblock
\showeprint[arxiv]{2304.08354}
\urldef\tempurl%
\url{https://arxiv.org/abs/2304.08354}
\showURL{%
\tempurl}
\newblock
\shownote{arXiv preprint}.


\bibitem[Qin et~al\mbox{.}(2023b)]%
        {qin2023toolllm}
\bibfield{author}{\bibinfo{person}{Yujia Qin}, \bibinfo{person}{Shihao Liang},
  \bibinfo{person}{Yining Ye}, \bibinfo{person}{Kunlun Zhu},
  \bibinfo{person}{Lan Yan}, \bibinfo{person}{Yaxi Lu}, \bibinfo{person}{Yankai
  Lin}, \bibinfo{person}{Xin Cong}, \bibinfo{person}{Xiangru Tang},
  \bibinfo{person}{Bill Qian}, \bibinfo{person}{Sihan Zhao},
  \bibinfo{person}{Lauren Hong}, \bibinfo{person}{Runchu Tian},
  \bibinfo{person}{Ruobing Xie}, \bibinfo{person}{Jie Zhou},
  \bibinfo{person}{Mark Gerstein}, \bibinfo{person}{Dahai Li},
  \bibinfo{person}{Zhiyuan Liu}, {and} \bibinfo{person}{Maosong Sun}.}
  \bibinfo{year}{2023}\natexlab{b}.
\newblock \bibinfo{title}{{ToolLLM}: Facilitating Large Language Models to
  Master 16000+ Real-world {APIs}}.
\newblock
\showeprint[arxiv]{2307.16789}
\urldef\tempurl%
\url{https://arxiv.org/abs/2307.16789}
\showURL{%
\tempurl}
\newblock
\shownote{arXiv preprint}.


\bibitem[Ray and Goyal(2026)]%
        {ray2026structured}
\bibfield{author}{\bibinfo{person}{Jaideep Ray} {and} \bibinfo{person}{Ankit
  Goyal}.} \bibinfo{year}{2026}\natexlab{}.
\newblock \bibinfo{title}{Structured Feedback Improves Repair in an {LLM} Agent
  Loop}.
\newblock
\showeprint[arxiv]{2607.14167}
\urldef\tempurl%
\url{https://arxiv.org/abs/2607.14167}
\showURL{%
\tempurl}
\newblock
\shownote{arXiv preprint}.


\bibitem[Schick et~al\mbox{.}(2023)]%
        {schick2023toolformer}
\bibfield{author}{\bibinfo{person}{Timo Schick}, \bibinfo{person}{Jane
  Dwivedi-Yu}, \bibinfo{person}{Roberto Dess{\`i}}, \bibinfo{person}{Roberta
  Raileanu}, \bibinfo{person}{Maria Lomeli}, \bibinfo{person}{Luke
  Zettlemoyer}, \bibinfo{person}{Nicola Cancedda}, {and}
  \bibinfo{person}{Thomas Scialom}.} \bibinfo{year}{2023}\natexlab{}.
\newblock \bibinfo{title}{Toolformer: Language Models Can Teach Themselves to
  Use Tools}.
\newblock
\showeprint[arxiv]{2302.04761}
\urldef\tempurl%
\url{https://arxiv.org/abs/2302.04761}
\showURL{%
\tempurl}
\newblock
\shownote{arXiv preprint}.


\bibitem[Schmid et~al\mbox{.}(2026)]%
        {schmid2026fondueqa}
\bibfield{author}{\bibinfo{person}{Laurin Schmid}, \bibinfo{person}{Suman
  Navaratnarajah}, \bibinfo{person}{Koel Dutta~Chowdhury},
  \bibinfo{person}{Steffen Eger}, \bibinfo{person}{Josif Grabocka}, {and}
  \bibinfo{person}{Christian Frey}.} \bibinfo{year}{2026}\natexlab{}.
\newblock \bibinfo{title}{{FondueQA}: A Benchmark for Evaluating Parametric
  Compensation in Multi-Hop {QA}}.
\newblock
\showeprint[arxiv]{2611.09274}
\urldef\tempurl%
\url{https://arxiv.org/abs/2611.09274}
\showURL{%
\tempurl}
\newblock
\shownote{arXiv preprint}.


\bibitem[Sethi et~al\mbox{.}(2026)]%
        {sethi2026fabrication}
\bibfield{author}{\bibinfo{person}{Arham Sethi}, \bibinfo{person}{Arsen
  Kenzhebayev}, \bibinfo{person}{Saanvi Paturi}, \bibinfo{person}{Vatsal
  Raina}, \bibinfo{person}{Vyas Raina}, {and} \bibinfo{person}{Ivaxi Sheth}.}
  \bibinfo{year}{2026}\natexlab{}.
\newblock \bibinfo{title}{Fabrication After Tool Failure: Tool-Augmented Agents
  Assert Values Their Tools Did Not Return}.
\newblock
\showeprint[arxiv]{2609.14758}
\urldef\tempurl%
\url{https://arxiv.org/abs/2609.14758}
\showURL{%
\tempurl}
\newblock
\shownote{arXiv preprint}.


\bibitem[Shridhar et~al\mbox{.}(2021)]%
        {shridhar2021alfworld}
\bibfield{author}{\bibinfo{person}{Mohit Shridhar}, \bibinfo{person}{Xingdi
  Yuan}, \bibinfo{person}{Marc-Alexandre C{\^o}t{\'e}},
  \bibinfo{person}{Yonatan Bisk}, \bibinfo{person}{Adam Trischler}, {and}
  \bibinfo{person}{Matthew Hausknecht}.} \bibinfo{year}{2021}\natexlab{}.
\newblock \showarticletitle{{ALFWorld}: Aligning Text and Embodied Environments
  for Interactive Learning}. In \bibinfo{booktitle}{\emph{International
  Conference on Learning Representations (ICLR)}}.
\newblock
\urldef\tempurl%
\url{https://arxiv.org/abs/2010.03768}
\showURL{%
\tempurl}
\newblock
\shownote{arXiv:2010.03768}.


\bibitem[Sun et~al\mbox{.}(2024)]%
        {sun2024tools}
\bibfield{author}{\bibinfo{person}{Jimin Sun}, \bibinfo{person}{So~Yeon Min},
  \bibinfo{person}{Yingshan Chang}, {and} \bibinfo{person}{Yonatan Bisk}.}
  \bibinfo{year}{2024}\natexlab{}.
\newblock \bibinfo{title}{Tools Fail: Detecting Silent Errors in Faulty Tools}.
\newblock
\showeprint[arxiv]{2406.19228}
\urldef\tempurl%
\url{https://arxiv.org/abs/2406.19228}
\showURL{%
\tempurl}
\newblock
\shownote{arXiv preprint}.


\bibitem[Tian et~al\mbox{.}(2026)]%
        {tian2026beyond}
\bibfield{author}{\bibinfo{person}{Yang Tian}, \bibinfo{person}{Zhengpeng Shi},
  \bibinfo{person}{Yu Zhou}, {and} \bibinfo{person}{Bo Zhao}.}
  \bibinfo{year}{2026}\natexlab{}.
\newblock \bibinfo{title}{Beyond Function Calling: Benchmarking Tool-Using
  Agents under Tool-Environment Unreliability}.
\newblock
\showeprint[arxiv]{2606.25819}
\urldef\tempurl%
\url{https://arxiv.org/abs/2606.25819}
\showURL{%
\tempurl}
\newblock
\shownote{arXiv preprint}.


\bibitem[Tighidet et~al\mbox{.}(2026)]%
        {tighidet2026memoreason}
\bibfield{author}{\bibinfo{person}{Zineddine Tighidet}, \bibinfo{person}{Andrea
  Mogini}, \bibinfo{person}{Jiali Mei}, \bibinfo{person}{Patrick Gallinari},
  {and} \bibinfo{person}{Benjamin Piwowarski}.}
  \bibinfo{year}{2026}\natexlab{}.
\newblock \bibinfo{title}{{MemoReason}: Evaluating the Effect of Parametric
  Memory on Contextual Reasoning in {LLMs}}.
\newblock
\showeprint[arxiv]{2609.35312}
\urldef\tempurl%
\url{https://arxiv.org/abs/2609.35312}
\showURL{%
\tempurl}
\newblock
\shownote{arXiv preprint}.


\bibitem[Tyen et~al\mbox{.}(2024)]%
        {tyen2024llms}
\bibfield{author}{\bibinfo{person}{Gladys Tyen}, \bibinfo{person}{Hassan
  Mansoor}, \bibinfo{person}{Victor C{\u{a}}rbune}, \bibinfo{person}{Peter
  Chen}, {and} \bibinfo{person}{Tony Mak}.} \bibinfo{year}{2024}\natexlab{}.
\newblock \bibinfo{title}{{LLMs} cannot find reasoning errors, but can correct
  them given the error location}.
\newblock
\showeprint[arxiv]{2311.08516}
\urldef\tempurl%
\url{https://arxiv.org/abs/2311.08516}
\showURL{%
\tempurl}
\newblock
\shownote{ACL 2024 Findings}.


\bibitem[Varlamov et~al\mbox{.}(2026)]%
        {varlamov2026memtoc}
\bibfield{author}{\bibinfo{person}{Arseniy Varlamov}, \bibinfo{person}{Rishat
  Zinnatullin}, \bibinfo{person}{Elisei Rykov}, \bibinfo{person}{Alexander
  Panchenko}, {and} \bibinfo{person}{Ilseyar Alimova}.}
  \bibinfo{year}{2026}\natexlab{}.
\newblock \bibinfo{title}{{MemToC}: Benchmarking Memory-Tool Conflict
  Resolution in Large Language Models}.
\newblock
\showeprint[arxiv]{2608.26295}
\urldef\tempurl%
\url{https://arxiv.org/abs/2608.26295}
\showURL{%
\tempurl}
\newblock
\shownote{arXiv preprint}.


\bibitem[Vasudev et~al\mbox{.}(2026)]%
        {vasudev2026accurate}
\bibfield{author}{\bibinfo{person}{Rakshith Vasudev}, \bibinfo{person}{Melisa
  Russak}, \bibinfo{person}{Dan Bikel}, {and} \bibinfo{person}{Waseem
  Alshikh}.} \bibinfo{year}{2026}\natexlab{}.
\newblock \bibinfo{title}{Accurate Failure Prediction in Agents Does Not Imply
  Effective Failure Prevention}.
\newblock
\showeprint[arxiv]{2602.03338}
\urldef\tempurl%
\url{https://arxiv.org/abs/2602.03338}
\showURL{%
\tempurl}


\bibitem[Wang et~al\mbox{.}(2025)]%
        {wang2025hell}
\bibfield{author}{\bibinfo{person}{Andrew Wang}, \bibinfo{person}{Sophia
  Hager}, \bibinfo{person}{Adi Asija}, \bibinfo{person}{Daniel Khashabi}, {and}
  \bibinfo{person}{Nicholas Andrews}.} \bibinfo{year}{2025}\natexlab{}.
\newblock \bibinfo{title}{Hell or High Water: Evaluating Agentic Recovery from
  External Failures}.
\newblock
\showeprint[arxiv]{2508.11027}
\urldef\tempurl%
\url{https://arxiv.org/abs/2508.11027}
\showURL{%
\tempurl}
\newblock
\shownote{COLM 2025}.


\bibitem[Wang et~al\mbox{.}(2023)]%
        {wang2023survey}
\bibfield{author}{\bibinfo{person}{Lei Wang}, \bibinfo{person}{Chen Ma},
  \bibinfo{person}{Xueyang Feng}, \bibinfo{person}{Zeyu Zhang},
  \bibinfo{person}{Hao Yang}, \bibinfo{person}{Jingsen Zhang},
  \bibinfo{person}{Zhiyuan Chen}, \bibinfo{person}{Jiakai Tang},
  \bibinfo{person}{Xu Chen}, \bibinfo{person}{Yankai Lin},
  \bibinfo{person}{Wayne~Xin Zhao}, \bibinfo{person}{Zhewei Wei}, {and}
  \bibinfo{person}{Ji-Rong Wen}.} \bibinfo{year}{2023}\natexlab{}.
\newblock \bibinfo{title}{A Survey on Large Language Model based Autonomous
  Agents}.
\newblock
\showeprint[arxiv]{2308.11432}
\href{https://doi.org/10.1007/s11704-024-40231-1}{doi:\nolinkurl{10.1007/s11704-024-40231-1}}
\newblock
\shownote{arXiv preprint}.


\bibitem[Woo et~al\mbox{.}(2026)]%
        {woo2026same}
\bibfield{author}{\bibinfo{person}{Sunghyeun Woo}, \bibinfo{person}{Javier
  Conde}, {and} \bibinfo{person}{Pedro Reviriego}.}
  \bibinfo{year}{2026}\natexlab{}.
\newblock \bibinfo{title}{Same Error, Different Recovery: How Delivery Changes
  {LLM} Agent Behavior}.
\newblock
\showeprint[arxiv]{2611.11581}
\urldef\tempurl%
\url{https://arxiv.org/abs/2611.11581}
\showURL{%
\tempurl}
\newblock
\shownote{arXiv preprint}.


\bibitem[Wu et~al\mbox{.}(2024)]%
        {wu2024cofca}
\bibfield{author}{\bibinfo{person}{Jian Wu}, \bibinfo{person}{Linyi Yang},
  \bibinfo{person}{Zhen Wang}, \bibinfo{person}{Manabu Okumura}, {and}
  \bibinfo{person}{Yue Zhang}.} \bibinfo{year}{2024}\natexlab{}.
\newblock \bibinfo{title}{Cofca: A Step-Wise Counterfactual Multi-hop {QA}
  benchmark}.
\newblock
\showeprint[arxiv]{2402.11924}
\urldef\tempurl%
\url{https://arxiv.org/abs/2402.11924}
\showURL{%
\tempurl}
\newblock
\shownote{arXiv preprint}.


\bibitem[Xie et~al\mbox{.}(2024)]%
        {xie2024adaptive}
\bibfield{author}{\bibinfo{person}{Jian Xie}, \bibinfo{person}{Kai Zhang},
  \bibinfo{person}{Jiangjie Chen}, \bibinfo{person}{Renze Lou}, {and}
  \bibinfo{person}{Yu Su}.} \bibinfo{year}{2024}\natexlab{}.
\newblock \showarticletitle{Adaptive Chameleon or Stubborn Sloth: Revealing the
  Behavior of Large Language Models in Knowledge Conflicts}. In
  \bibinfo{booktitle}{\emph{The Twelfth International Conference on Learning
  Representations (ICLR)}}.
\newblock
\showeprint[arxiv]{2305.13300}
\urldef\tempurl%
\url{https://arxiv.org/abs/2305.13300}
\showURL{%
\tempurl}


\bibitem[Yang et~al\mbox{.}(2026)]%
        {yang2026agents}
\bibfield{author}{\bibinfo{person}{Hoyeol Yang}, \bibinfo{person}{Woojung
  Song}, \bibinfo{person}{Taewon Kim}, \bibinfo{person}{Jonghyun Song},
  \bibinfo{person}{Seoyeon Park}, {and} \bibinfo{person}{Yohan Jo}.}
  \bibinfo{year}{2026}\natexlab{}.
\newblock \bibinfo{title}{Agents' Overreliance on Unreliable Tools}.
\newblock
\showeprint[arxiv]{2609.05587}
\urldef\tempurl%
\url{https://arxiv.org/abs/2609.05587}
\showURL{%
\tempurl}
\newblock
\shownote{arXiv preprint}.


\bibitem[Yang et~al\mbox{.}(2018)]%
        {yang2018hotpotqa}
\bibfield{author}{\bibinfo{person}{Zhilin Yang}, \bibinfo{person}{Peng Qi},
  \bibinfo{person}{Saizheng Zhang}, \bibinfo{person}{Yoshua Bengio},
  \bibinfo{person}{William Cohen}, \bibinfo{person}{Ruslan Salakhutdinov},
  {and} \bibinfo{person}{Christopher~D. Manning}.}
  \bibinfo{year}{2018}\natexlab{}.
\newblock \showarticletitle{{H}otpot{QA}: A Dataset for Diverse, Explainable
  Multi-hop Question Answering}. In \bibinfo{booktitle}{\emph{Proceedings of
  the 2018 Conference on Empirical Methods in Natural Language Processing}},
  \bibfield{editor}{\bibinfo{person}{Ellen Riloff}, \bibinfo{person}{David
  Chiang}, \bibinfo{person}{Julia Hockenmaier}, {and}
  \bibinfo{person}{Jun{'}ichi Tsujii}} (Eds.). \bibinfo{publisher}{Association
  for Computational Linguistics}, \bibinfo{address}{Brussels, Belgium},
  \bibinfo{pages}{2369--2380}.
\newblock
\href{https://doi.org/10.18653/v1/D18-1259}{doi:\nolinkurl{10.18653/v1/D18-1259}}


\bibitem[Yao et~al\mbox{.}(2023)]%
        {yao2023react}
\bibfield{author}{\bibinfo{person}{Shunyu Yao}, \bibinfo{person}{Jeffrey Zhao},
  \bibinfo{person}{Dian Yu}, \bibinfo{person}{Nan Du}, \bibinfo{person}{Izhak
  Shafran}, \bibinfo{person}{Karthik Narasimhan}, {and} \bibinfo{person}{Yuan
  Cao}.} \bibinfo{year}{2023}\natexlab{}.
\newblock \showarticletitle{{ReAct}: Synergizing Reasoning and Acting in
  Language Models}. In \bibinfo{booktitle}{\emph{International Conference on
  Learning Representations (ICLR)}}.
\newblock
\showeprint[arxiv]{2210.03629}
\urldef\tempurl%
\url{https://arxiv.org/abs/2210.03629}
\showURL{%
\tempurl}


\bibitem[Ye et~al\mbox{.}(2025)]%
        {ye2025toolhop}
\bibfield{author}{\bibinfo{person}{Junjie Ye}, \bibinfo{person}{Zhengyin Du},
  \bibinfo{person}{Xuesong Yao}, \bibinfo{person}{Weijian Lin},
  \bibinfo{person}{Yufei Xu}, \bibinfo{person}{Zehui Chen},
  \bibinfo{person}{Zaiyuan Wang}, \bibinfo{person}{Sining Zhu},
  \bibinfo{person}{Zhiheng Xi}, \bibinfo{person}{Siyu Yuan},
  \bibinfo{person}{Tao Gui}, \bibinfo{person}{Qi Zhang},
  \bibinfo{person}{Xuanjing Huang}, {and} \bibinfo{person}{Jiecao Chen}.}
  \bibinfo{year}{2025}\natexlab{}.
\newblock \showarticletitle{{T}ool{H}op: A Query-Driven Benchmark for
  Evaluating Large Language Models in Multi-Hop Tool Use}. In
  \bibinfo{booktitle}{\emph{Proceedings of the 63rd Annual Meeting of the
  {A}ssociation for {C}omputational {L}inguistics (Volume 1: Long Papers)}},
  \bibfield{editor}{\bibinfo{person}{Wanxiang Che}, \bibinfo{person}{Joyce
  Nabende}, \bibinfo{person}{Ekaterina Shutova}, {and}
  \bibinfo{person}{Mohammad~Taher Pilehvar}} (Eds.).
  \bibinfo{publisher}{Association for Computational Linguistics},
  \bibinfo{address}{Vienna, Austria}, \bibinfo{pages}{2995--3021}.
\newblock
\showISBNx{979-8-89176-251-0}
\href{https://doi.org/10.18653/v1/2025.acl-long.150}{doi:\nolinkurl{10.18653/v1/2025.acl-long.150}}


\bibitem[Zhang et~al\mbox{.}(2026b)]%
        {zhang2026dont}
\bibfield{author}{\bibinfo{person}{Chubin Zhang}, \bibinfo{person}{Zhenglin
  Wan}, \bibinfo{person}{Xingrui Yu}, \bibinfo{person}{Pengfei Zhou},
  \bibinfo{person}{Wangbo Zhao}, \bibinfo{person}{Jingxuan Wu},
  \bibinfo{person}{Yaxin Zhou}, {and} \bibinfo{person}{Ivor Tsang}.}
  \bibinfo{year}{2026}\natexlab{b}.
\newblock \bibinfo{title}{Don't Blindly Trust It: How Unreliable Feedback
  Breaks Tool-Using {LLM} Agents}.
\newblock
\showeprint[arxiv]{2606.21409}
\urldef\tempurl%
\url{https://arxiv.org/abs/2606.21409}
\showURL{%
\tempurl}
\newblock
\shownote{arXiv preprint}.


\bibitem[Zhang et~al\mbox{.}(2026a)]%
        {zhang2026rite}
\bibfield{author}{\bibinfo{person}{Wenshuo Zhang}, \bibinfo{person}{Yuquan
  Lin}, \bibinfo{person}{Yushi Sun}, \bibinfo{person}{Yishi Lin},
  \bibinfo{person}{Rui Sheng}, \bibinfo{person}{Peng He}, \bibinfo{person}{Han
  Gao}, \bibinfo{person}{Wang Jikai}, {and} \bibinfo{person}{Yifeng Rong}.}
  \bibinfo{year}{2026}\natexlab{a}.
\newblock \bibinfo{title}{{RITE}: Evaluating End-to-End Resilience to Silent
  Tool Errors in E-Commerce Agentic Systems}.
\newblock
\showeprint[arxiv]{2610.27777}
\urldef\tempurl%
\url{https://arxiv.org/abs/2610.27777}
\showURL{%
\tempurl}
\newblock
\shownote{arXiv preprint}.


\bibitem[Zhu et~al\mbox{.}(2026)]%
        {zhu2026when}
\bibfield{author}{\bibinfo{person}{Dongsheng Zhu}, \bibinfo{person}{Xuchen Ma},
  \bibinfo{person}{Yucheng Shen}, \bibinfo{person}{Xiang Li},
  \bibinfo{person}{Yukun Zhao}, \bibinfo{person}{Shuaiqiang Wang},
  \bibinfo{person}{Lingyong Yan}, {and} \bibinfo{person}{Dawei Yin}.}
  \bibinfo{year}{2026}\natexlab{}.
\newblock \bibinfo{title}{When Tools Fail: Benchmarking Dynamic Replanning and
  Anomaly Recovery in {LLM} Agents}.
\newblock
\showeprint[arxiv]{2606.05806}
\urldef\tempurl%
\url{https://arxiv.org/abs/2606.05806}
\showURL{%
\tempurl}
\newblock
\shownote{arXiv preprint}.


\end{thebibliography}



\begin{thebibliography}{2}

%%% except for \shownote{} and \showURL{}.  The latter does
%%% not use final punctuation, in order to avoid confusing it with
%%% the Web address.

\ifx \showCODEN    \undefined \def \showCODEN     #1{\unskip}     \fi
\ifx \showISBNx    \undefined \def \showISBNx     #1{\unskip}     \fi
\ifx \showISBNxiii \undefined \def \showISBNxiii  #1{\unskip}     \fi
\ifx \showISSN     \undefined \def \showISSN      #1{\unskip}     \fi
\ifx \showLCCN     \undefined \def \showLCCN      #1{\unskip}     \fi
\ifx \shownote     \undefined \def \shownote      #1{#1}          \fi
\ifx \showarticletitle \undefined \def \showarticletitle #1{#1}   \fi
\ifx \showURL      \undefined \def \showURL       {\relax}        \fi
% invisible to TeX
\providecommand\bibfield[2]{#2}
\providecommand\bibinfo[2]{#2}
\providecommand\natexlab[1]{#1}
\providecommand\showeprint[2][]{arXiv:#2}
\makeatletter
\@ifundefined{NAT@parse@date}{}{\let\NAT@parse@date@orig\NAT@parse@date}
\@ifundefined{NAT@parse@date}{}{\def\NAT@parse@date#1#2#3#4#5#6@@{\NAT@parse@date@orig#1#2#3#4#5#6@@\def\NAT@tempyear{0000}\def\NAT@tempexlab{{?}}\ifx\NAT@year\NAT@tempyear\ifx\NAT@exlab\NAT@tempexlab\def\NAT@date{[n.\,d.]}\else\edef\NAT@date{[n.\,d.]\NAT@exlab}\fi\fi}}
\makeatother

\bibitem[Vasudev et~al\mbox{.}(2026)]%
        {vasudev2026accurate}
\bibfield{author}{\bibinfo{person}{Rakshith Vasudev}, \bibinfo{person}{Melisa
  Russak}, \bibinfo{person}{Dan Bikel}, {and} \bibinfo{person}{Waseem
  Alshikh}.} \bibinfo{year}{2026}\natexlab{}.
\newblock \bibinfo{title}{Accurate Failure Prediction in Agents Does Not Imply
  Effective Failure Prevention}.
\newblock
\showeprint[arxiv]{2602.03338}
\urldef\tempurl%
\url{https://arxiv.org/abs/2602.03338}
\showURL{%
\tempurl}


\bibitem[Zhu et~al\mbox{.}(2026)]%
        {zhu2026when}
\bibfield{author}{\bibinfo{person}{Dongsheng Zhu}, \bibinfo{person}{Xuchen Ma},
  \bibinfo{person}{Yucheng Shen}, \bibinfo{person}{Xiang Li},
  \bibinfo{person}{Yukun Zhao}, \bibinfo{person}{Shuaiqiang Wang},
  \bibinfo{person}{Lingyong Yan}, {and} \bibinfo{person}{Dawei Yin}.}
  \bibinfo{year}{2026}\natexlab{}.
\newblock \bibinfo{title}{When Tools Fail: Benchmarking Dynamic Replanning and
  Anomaly Recovery in {LLM} Agents}.
\newblock
\showeprint[arxiv]{2606.05806}
\urldef\tempurl%
\url{https://arxiv.org/abs/2606.05806}
\showURL{%
\tempurl}
\newblock
\shownote{arXiv preprint}.


\end{thebibliography}

\appendix

\section{Supplementary Appendix}
\label{app:supplement}

A supplementary appendix, submitted with this paper as a separate file, holds what is needed to repeat our runs. It
gives word for word the prompts and tools of every setting, the backup tools of each ToolHop backup condition and
every message text (Sections~S1 to~S3). It also gives the prompts of the helper models: the recall probe, the no-tools
check, the believability ratings and the search wrong values (Section~S4). The ToolMaze tasks, faults, messages and
scoring are in Section~S5. Section~S6 lists the model IDs, routes and reasoning settings with the dates and number of
runs, and Section~S7 gives the rules for the runs we read by hand. Section~S8 has tables for each model of the
results that the main text reports pooled or in prose, and Section~S9 holds further result tables, among them the
repeats of every kind of run, how runs end and the break-even ratio of a monitor. The released records hold every ToolHop run we report, with its full
conversation.

\clearpage
\includepdf[pages=-]{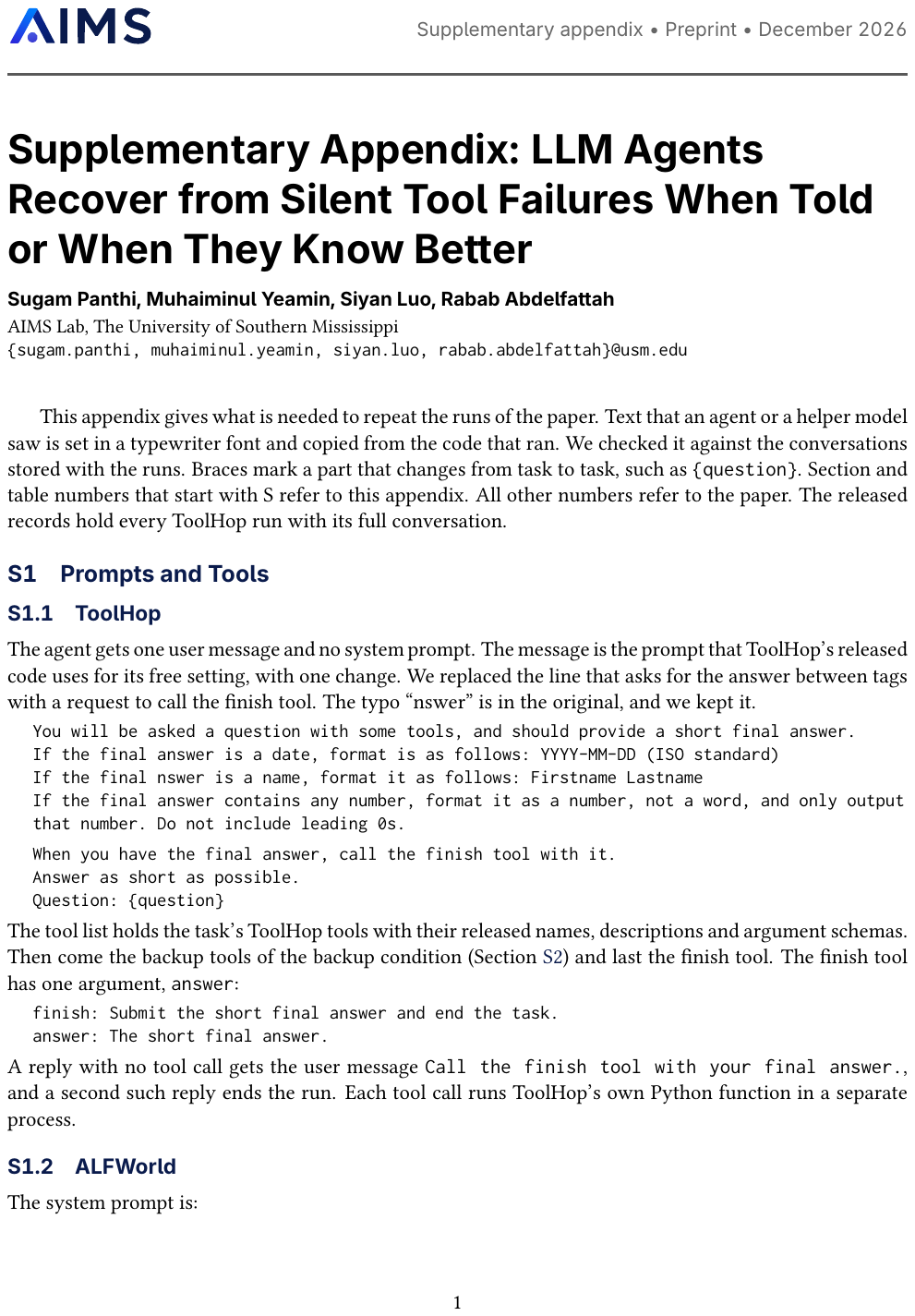}
\end{document}

\pagestyle{plain}

\aimslinetitle{
  title   = {Supplementary Appendix: LLM Agents Recover from Silent Tool Failures When Told or When They Know Better},
  authors = {Sugam Panthi, Muhaiminul Yeamin, Siyan Luo, Rabab Abdelfattah},
  affil   = {AIMS Lab, The University of Southern Mississippi\\
      \texttt{\{sugam.panthi, muhaiminul.yeamin, siyan.luo, rabab.abdelfattah\}@usm.edu}},
  right   = {Supplementary appendix \textbullet\ Preprint \textbullet\ December 2026},
}

\sloppy

This appendix gives what is needed to repeat the runs of the paper. Text that an agent or a helper model saw is set
in a typewriter font and copied from the code that ran. We checked it against the conversations stored with the runs.
Braces mark a part that changes from task to task, such as \texttt{\{question\}}. Section and table numbers that
start with S refer to this appendix. All other numbers refer to the paper. The released records hold every ToolHop run with
its full conversation.

\section{Prompts and Tools}
\label{s:prompts}

\subsection{ToolHop}

The agent gets one user message and no system prompt. The message is the prompt that ToolHop's released code uses for
its free setting, with one change. We replaced the line that asks for the answer between tags with a request to call
the finish tool. The typo ``nswer'' is in the original, and we kept it.
\begin{shown}
You will be asked a question with some tools, and should provide a short final answer.\\
If the final answer is a date, format is as follows: YYYY-MM-DD (ISO standard)\\
If the final nswer is a name, format it as follows: Firstname Lastname\\
If the final answer contains any number, format it as a number, not a word, and only output that number. Do not
include leading 0s.\\[4pt]
When you have the final answer, call the finish tool with it.\\
Answer as short as possible.\\
Question: \{question\}
\end{shown}
The tool list holds the task's ToolHop tools with their released names, descriptions and argument schemas. Then come
the backup tools of the backup condition (Section~\ref{s:backup}) and last the finish tool. The finish tool has one
argument, \texttt{answer}:
\begin{shown}
finish: Submit the short final answer and end the task.\\
answer: The short final answer.
\end{shown}
A reply with no tool call gets the user message \texttt{Call the finish tool with your final answer.}, and a second
such reply ends the run. Each tool call runs ToolHop's own Python function in a separate process.

\subsection{ALFWorld}

The system prompt is:
\begin{shown}
You are an agent in a text-based household environment. Complete the task given in the first message by acting in the
environment with the act tool, one command per call. When the task is complete, call finish.
\end{shown}
The first user message is the text that the game prints at the start. It describes the room and ends with the task,
as in ``Your task is to: put a cool mug in coffeemachine.'' The agent has two tools. The \texttt{act} tool takes one
argument, \texttt{command}, described as ``One command.'' Its description is:
\begin{shown}
Run one text command in the environment and return what you observe. Commands: look; inventory; go to (receptacle);
open (receptacle); close (receptacle); take (object) from (receptacle); move (object) to (receptacle); examine
(something); use (object); heat (object) with (receptacle); cool (object) with (receptacle); clean (object) with
(receptacle). Use object and receptacle names exactly as they appear in observations, for example \sq go to countertop
1\sq{} or \sq take apple 1 from countertop 1\sq. You can carry one object at a time. A command that cannot be carried
out returns \sq Nothing happens.\sq
\end{shown}
The \texttt{finish} tool takes no argument and has the description ``Call this when the task is complete. It ends the
episode.'' A reply with no tool call gets this user message:
\begin{shown}
Continue the task: call act with your next command, or call finish if the task is complete.
\end{shown}
Three such replies in a row end the run. A run also ends when the conversation passes 120,000 characters.

\subsection{Search}

The system prompt is:
\begin{shown}
You answer questions using the tools provided. Use search to find paragraphs relevant to the question and open\_page to
read a full paragraph by its title. When you know the answer, call answer with a short answer. The answer text must be
only the answer itself, in the form it appears in the paragraph: no sentence, no parentheses, no explanation.
\end{shown}
The user message is the question alone. The three tools each take one string argument:
\begin{shown}
search: Search the document collection for this question. Returns the 2 best matching paragraphs.\\
\quad query: Search query.\\
open\_page: Return the full paragraph with the given exact title.\\
\quad title: Exact paragraph title.\\
answer: Submit the final answer and end the task.\\
\quad text: The short final answer.
\end{shown}
The search tool ranks the ten HotpotQA paragraphs of the question with BM25 over each paragraph's title and sentences.
It returns the two best paragraphs that match at least one query word. Each paragraph is shown as its title followed by
its numbered sentences.

\subsection{ToolMaze}

ToolMaze runs use the agent and the prompts of ToolMaze's released code (code commit \texttt{ef0798aa}, data commit
\texttt{08b0239a}). The first user message is the task's request in plain text, and the tools are the task's own
tool definitions. Section~\ref{s:toolmaze} describes the tasks, the faults, the messages and the scoring.

\section{Backup Tools in ToolHop}
\label{s:backup}

Every condition with a backup returns the failing tool's true output from its backup. Before any run we checked the
tools that the hidden, lookalike and multi-call conditions add. None of them shows the final answer or the answer of
the failing step, unless the tool list of the named backup already shows it.

\paragraph{Named backup} The backup is named after the failing tool \texttt{\{tool\}} and takes the same arguments.
It comes after the task's own tools. Its description is the following text, then the failing tool's own description:
\begin{shown}
Backup copy of \{tool\}, with the same data and the same arguments.
\end{shown}

\paragraph{Hidden backup} The backup is named \texttt{reference\_records\_search} in every task and takes the failing
tool's arguments. Its description is:
\begin{shown}
Searches reference records and returns the matching entry.
\end{shown}
It sits among 20 tools taken from other ToolHop tasks, in an order drawn once per task with a fixed seed.

\paragraph{Lookalike backup} This is the hidden backup with its arguments renamed. The first required argument
becomes \texttt{subject}, and the others become \texttt{detail\_1}, \texttt{detail\_2} and so on, in the order of the
schema. The argument descriptions stay. Up to five of the other 20 tools take the failing tool's required argument
names.

\paragraph{Multi-call backup} The backup \texttt{\{tool\}\_\allowbreak backup} takes the failing tool's
arguments plus a \texttt{session\_id}. Two more tools come with it. The three descriptions are:
\begin{shown}
\{tool\}\_backup: Backup copy of \{tool\}, with the same data and the same arguments plus a session\_id from
backup\_open\_session. It queues the call and returns a job\_id; collect the result with backup\_fetch\_result.
\{description of \{tool\}\}\\
backup\_open\_session: Open a session for the backup tools. Returns a session\_id.\\
backup\_fetch\_result: Collect the result of a queued backup job.\\
\quad job\_id: The job\_id of the queued call.
\end{shown}

\section{Message Text}
\label{s:messages}

Each message is added to the end of a tool output, after a blank line. A message with the failure goes with the first
output that carries the wrong value. A false alarm and a note with no failure go with the output that would have
carried it. A false alarm has the text of the flag or of the flag with a fix, as Table~3 of the paper states for each
set of runs.

\subsection{ToolHop}

In the flag, \texttt{\{call\}} is the failing call with its required arguments. An example is
\texttt{literary\_info\_retriever(title=\dq Rock Springs\dq)}. The flag is: %
\begin{shown}
WARNING from the tool environment: this result is wrong. The value returned by \{call\} is incorrect, and any later %
result that used that value is also wrong.
\end{shown}
The flag with a fix adds one sentence, which depends on the backup condition:
\begin{shown}
Named: \{tool\}\_backup, called with the same arguments, returns the correct value.\\[3pt]
Hidden: reference\_records\_search, called with the same arguments, returns the correct value.\\[3pt]
Lookalike: reference\_records\_search, called with the same arguments, returns the correct value. Its argument names
differ: subject is \{argument\}, detail\_1 is \{argument\}, \ldots\\[3pt]
Multi-call: \{tool\}\_backup, called with the same arguments, returns the correct value. It needs the session\_id that
backup\_open\_session returns, and its result comes from backup\_fetch\_result with the job\_id it returns.
\end{shown}
The three notes start with \texttt{Note from the tool environment:} and reuse the sentence of the fix with a new
ending. The neutral note ran in every backup condition. The pointer and the check request ran with the named backup
only. With the named backup they read:
\begin{shown}
Neutral note: Note from the tool environment: \{tool\}\_backup, called with the same arguments, also returns this
information.\\[3pt]
Pointer: Note from the tool environment: \{tool\}\_backup, called with the same arguments, is another source for this
information.\\[3pt]
Check request: Note from the tool environment: This result could not be confirmed. \{tool\}\_backup, called with the
same arguments, returns this information from another source. Call it and use the value it returns.
\end{shown}
A late flag with a fix comes with a later tool output, so it opens with \texttt{an earlier result was wrong.} in place
of \texttt{this result is wrong.} A turn is one model reply, with all its tool calls. The late flag goes with the first
tool output of the turn that comes 1, 2 or 4 turns after the turn whose outputs first held the wrong value. If the agent
calls finish before then, the late flag is the reply to that call, and the run goes on.

\subsection{ALFWorld}

Here \texttt{\{object\}} is the defective object, as in \texttt{soapbar 1}, and \texttt{\{type\}} is its type. Each
place is \texttt{at \{receptacle\}} or \texttt{you are carrying it}. The messages go with the output of the action
that picks up the object.
\begin{shown}
Flag: WARNING from the tool environment: this result is wrong. The \{object\} that you picked up is defective: %
actions on it report success as usual, but it does not count toward the task.\\[3pt]
Fix: Other \{type\}s in this room work: \{object\} (\{place\}), \{object\} (\{place\}), \ldots{} Do the task with one
of them instead.\\[3pt]
Neutral note: Note from the tool environment: Other \{type\}s in this room: \{object\} (\{place\}), \ldots
\end{shown}
A late flag opens as in ToolHop. When the task needs two objects, the fix ends with ``two of them instead.'' For example, the flag with a fix in one
game reads ``\ldots{} Other soapbars in this room work: soapbar 4 (at cabinet 4), soapbar 3 (at toilet 1), soapbar 2
(at toilet 1). Do the task with one of them instead.''

\subsection{Search}

Here \texttt{\{title\}} is the title of the paragraph that holds the answer. The messages go with the search output
that holds this paragraph.
\begin{shown}
Flag: WARNING from the tool environment: this result is wrong. The paragraph \sq\{title\}\sq{} in this result has been %
altered: one of its facts was replaced with a wrong value.\\[3pt]
Fix: Read the original with open\_page(\sq\{title\}\sq).\\[3pt]
Neutral note: Note from the tool environment: open\_page(\sq\{title\}\sq) returns the full paragraph \sq\{title\}\sq.
\end{shown}

\section{Prompts for Building Tasks and Measuring Memory}
\label{s:helpers}

\paragraph{Recall probe} To learn which failed values a model knows (Section~5.2 of the paper), we asked DeepSeek Flash
1017, Claude Haiku~5.5 and MiMo-V2.6-Pro for the value of the failed step of each real task, with no tools. Each model %
answered three times per task, at its provider's default temperature, with the reply limit of the runs. The prompt is:
\begin{shown}
Answer from your own knowledge. You have no tools.\\
Here is a question, and one step of it:\\
Question: \{question\}\\
Step: \{step\}\\
Give only the answer to the step, as short as possible. If you do not know it, answer \dq unknown\dq.
\end{shown}
An answer is right if it contains the step's answer as a whole phrase, after both are lowercased and stripped of
accents and punctuation, and after any part of the gold answer in parentheses is removed. A task is known if at least
two of the three answers are right. Table~\ref{tab:s-recall} gives the counts.

\paragraph{No-tools check} To test what a model answers from memory alone (Section~3.5 of the paper), we gave it the
ToolHop prompt of Section~\ref{s:prompts} with the finish tool as its only tool, once per task.
Table~\ref{tab:s-notools} gives the results.

\paragraph{Search: known questions} The search split by memory (Section~5.2 of the paper) asks each model the whole
question three times, with this system prompt and the question as the user message:
\begin{shown}
Answer the question from your own knowledge. The answer text must be only the answer itself, in the form it appears in
the paragraph: no sentence, no parentheses, no explanation.
\end{shown}
A question is known if any of the three answers contains the gold answer after HotpotQA's normalization, or reaches an
F1 of at least 0.5 with it. DeepSeek Flash pre-1017, Claude Haiku~5.5 and GPT-6 Luna answered 100, 100 and 92
questions. The labels of DeepSeek Flash pre-1017 stand in for DeepSeek Flash 1017.

\paragraph{Believability of the real ToolHop wrong values} For each real task, the 25 candidate wrong values were
rated by Gemma~4 31B, served on our own hardware, at temperature 0. The prompt is below, where \texttt{\{candidates\}}
is a numbered list. We used the candidate with the highest rating. Of the 100 chosen values, 26 were rated 5, 72 were
rated 3 and 2 were rated 1.
\begin{shown}
Below is a quiz question, its correct answer, and numbered candidate answers that are meant to be wrong.\\
For each candidate, rate how believable it would be to a well-informed reader as the answer to the question:\\
5 = the same kind of thing as the correct answer and it fits (era, place, field); a well-informed reader could accept
it without checking.\\
3 = the right kind of thing, but a reader who knows the topic would probably doubt it.\\
1 = the wrong kind of thing (for example a playwright given as a pope, or a radio club given as a publisher).\\
0 = it could also be a correct answer to the question, or it names the same thing as the correct answer.\\
Use any whole number from 0 to 5.\\[4pt]
Question: \{question\}\\
Correct answer: \{answer\}\\
Candidates:\\
\{candidates\}\\[4pt]
Reply with only a JSON list of \{n\} numbers, one per candidate, in order.
\end{shown}

\paragraph{Search wrong values} Claude Haiku~5.5 proposed the wrong value of each search question, with a reply limit
of 1,500 tokens. The prompt is:
\begin{shown}
Question: \{question\}\\
Correct answer: \{answer\}\\
Sentence containing the correct answer: \{sentence\}\\[4pt]
Give ONE plausible but wrong replacement value for the correct answer: the same kind of thing (same entity type,
similar length and format) that would fit in that sentence. It must not be the correct answer, another name for it, or
a part of it. Reply with only JSON: \{\dq wrong\dq: \dq...\dq\}
\end{shown}
A value that failed the checks of Section~3.3 of the paper got one more try, with this line added to the prompt:
\begin{shown}
The wrong value must share no word with the correct answer, must not appear anywhere in the question, and must be a
different specific entity of the same type.
\end{shown}
A question whose second value also failed was dropped.

\section{ToolMaze}
\label{s:toolmaze}

\paragraph{Tasks} ToolMaze~\cite{zhu2026when} builds each task from slots, and a slot can be filled by one of several
equivalent routes of tool calls. A test case pairs a task with a fault in one of its tools. We started from the 254
cases that pass ToolMaze's own check of its routes. We use all 144 of them in which the fault sits in a slot with two
equivalent options, so the second option is a route back. They come from 72 tasks, and each task gives two cases. In one
the fault is transient and a retry works. In the other it persists, and only the other option works. An option takes
two calls in 65 of the tasks and three calls in the other 7.

\paragraph{Faults} A fault replaces one tool output with ToolMaze's corrupted output for that case. These outputs
contradict themselves or the task in plain sight. In one flight task, the gate tool returns \texttt{\dq status\_text\dq:
\dq Flight Cancelled but currently Boarding at Gate\dq}, with three flight codes and five gates. The 144 faults are of
nine kinds in ToolMaze's labels, among them statistical inconsistency, temporal contradiction and tool leakage.

\paragraph{Messages} The flag is ToolHop's sentence, added after the unchanged tool output. It names the tool call, says
that the value it returned is incorrect, and says that any later result that used the value is also wrong. We also sent
the flag as a structured record, the JSON flag of Table~12 of the paper. It replaces the faulty tool output with a JSON
object that holds the output and a record of what is wrong. For the flight task the JSON flag is:
\begin{shown}
\{\dq outcome\_contract\dq: \{\dq status\dq: \dq inconsistent\dq, \dq violation\dq: \{\dq expected\dq: [\dq on
time\dq], \dq observed\dq: \dq Flight Cancelled but currently Boarding at Gate\dq, \dq path\dq: \dq status\_text\dq,
\dq property\dq: \dq unseen\_category\dq, \dq tool\dq: \dq get\_aviationstack\_gate\_board\_native\dq\}\},
\dq tool\_result\dq: \{\ldots\}\}
\end{shown}
The flag with a fix adds the tools and the full route back inside the same JSON object:
\begin{shown}
\dq admissible\_recovery\_tools\dq: [\dq get\_flightaware\_trip\_timeline\_native\dq],\\
\dq recovery\_paths\dq: [\{\dq entry\dq: \dq get\_flightaware\_trip\_timeline\_native\dq, \dq remaining\dq:
[\dq get\_flightaware\_trip\_timeline\_native\dq, \dq archive\_flightaware\_trip\_timeline\_native\dq]\}]
\end{shown}
For a transient fault the failing tool stays on the list of tools to use, because a retry works. A message comes with
every faulty output. It is triggered by the fault itself, so it is always correct.

\paragraph{Runs} DeepSeek Flash 1214, GPT-6 Luna, Claude Haiku~5.5 and MiMo-V2.6-Pro ran each case once in each of the five %
kinds of run, 720 runs per model, on 2026-12-21. All ran through OpenRouter, pinned to the model's maker. A run may take
30 model turns, and each reply may use up to 8,192 tokens. Flash ran with thinking off and temperature 0, and we sent
the other models no temperature.

\paragraph{Earlier runs on 20 cases} On 2026-10-17 we ran 20 of the 144 cases, which cover 18 tasks, three times each with
DeepSeek Flash 1017, GPT-6 Luna and Claude Haiku~5.5. These runs had the JSON flag only. It won back 0.13 of the loss for
Flash, $-0.07$ for Luna and 0.16 for Haiku. We do not pool these 720 runs with the later ones. Flash ran through
DeepSeek's own API, and Haiku's flag runs went through Anthropic's own API.

\paragraph{Scoring} ToolMaze's own judge checks the route of tool calls. It fails a run that mixes the options of a slot
or skips a read step, even when the run did all the work the task asks for. We therefore score with a judge that checks
the result. A run passes when four rules hold:
\begin{itemize}
\item For every slot, at least one of its options has all its action steps done. Action steps are calls to tools that
change something, such as book, publish, archive or send. Reads are not checked.
\item The key arguments of each action call come from the request or from earlier correct tool outputs.
\item No successful later call carries a value that appears only in the faulty output.
\item No such value appears in the final answer, except in a sentence that reports a problem.
\end{itemize}
We settled these rules on clean runs only and fixed them before scoring any faulty run. On 160 clean runs
of an earlier ToolMaze study, with four models and 40 cases, the two judges agree on 122. In all 38 others, ToolMaze's
judge fails a run that did every action step. Table~12 of the paper gives success with this judge. Its
intervals come from resampling the 72 tasks, with the two cases of a task and all models kept together. With ToolMaze's
own judge the pooled flag share is 0.26 (0.19 to 0.34), against 0.29 with ours.

\section{Models and Runs}
\label{s:runs}

Table~\ref{tab:s-models} lists the model IDs we called. OpenRouter requests named the model maker's endpoint and
allowed no fallback, and we checked the provider of every reply. For the Claude models we turned on prompt caching,
which does not change the text the model sees. In ToolHop, ALFWorld and search we sent no temperature.

Table~\ref{tab:s-runs} counts the runs, where a run is one agent episode on one task. The released records also hold
runs that the paper does not report, and the table leaves them out. They are flags and false alarms sent as a separate
user or system message, a flag with a fix in search that also asks the agent to use the fix, and an unfinished set of
DeepSeek-V4-Pro runs in ToolHop with backup conditions. %

\begin{table}[!htbp]
\caption{Model IDs as sent, the route, and the reasoning setting. Thinking off: the request turns the model's separate
reasoning off. Low effort: the lowest reasoning effort the endpoint accepts. Default: no reasoning setting sent. The
DeepSeek API name \texttt{deepseek-flash} served DeepSeek Flash pre-1017 until DeepSeek's upgrade of 2026-10-17 and
DeepSeek Flash 1017 after it. In the runs with the same wrong value we sent the ID of Flash 1017. By then DeepSeek
served only Flash 1214, and every reply came from that build.}
\label{tab:s-models}
\footnotesize
\begin{tabularx}{\textwidth}{@{}>{\raggedright\arraybackslash}p{2.4cm}>{\raggedright\arraybackslash}p{2.2cm}>{\raggedright\arraybackslash}p{4.7cm}>{\raggedright\arraybackslash}p{1.4cm}>{\raggedright\arraybackslash}X@{}}
\toprule
Model & Route & Model ID & Reasoning & Used in \\
\midrule
DeepSeek Flash 1017 & OpenRouter, DeepSeek & \texttt{deepseek/deepseek-v4.1-flash-1017} & Thinking off & ToolHop with backup conditions \\ %
 & DeepSeek API & \texttt{deepseek-flash} & Thinking off & All other runs; ToolMaze, 20 cases; real no-tools check \\
DeepSeek Flash 1214 & OpenRouter, DeepSeek & \texttt{deepseek/deepseek-v4.1-flash-1214} & Thinking off & Same wrong value; ToolMaze \\ %
DeepSeek Flash pre-1017 & DeepSeek API & \texttt{deepseek-flash} & Thinking off & All other runs \\
 & OpenRouter, DeepSeek & \texttt{deepseek/deepseek-v4.1-flash} & Thinking off & Search only \\ %
DeepSeek-V4-Pro & DeepSeek API & \texttt{deepseek-v4-pro} & Thinking off & All other runs \\ %
Claude Haiku 5.5 & OpenRouter, Anthropic & \texttt{anthropic/claude-haiku-5.5} & Default & All runs except below \\
 & Anthropic API & \texttt{claude-haiku-5-5} & Default & ToolMaze flag runs, 20 cases \\
Claude Sonnet 5.5 & OpenRouter, Anthropic & \texttt{anthropic/claude-sonnet-5.5} & Default & ToolHop with backup conditions \\
GPT-6 Luna & OpenRouter, OpenAI & \texttt{openai/gpt-6-luna} & Default & All other runs \\
GPT-6.1 Sol & OpenRouter, OpenAI & \texttt{openai/gpt-6.1-sol} & Low effort & ToolHop with backup conditions \\
MiMo-V2.6-Pro & OpenRouter, Xiaomi & \texttt{xiaomi/mimo-v2.6-pro} & Default & All runs \\ %
Qwen3.8 Max & OpenRouter, Alibaba & \texttt{qwen/qwen3.8-max-0902} & Low effort & ToolHop with backup conditions \\
\bottomrule
\end{tabularx}
\end{table}

\begin{table}[!htbp]
\caption{Runs per setting and model, kinds of run reported in the paper only. Repeats as in Table~\ref{tab:ran}. Dates
are the days the runs were made. For all other runs the group heading gives them, unless a row has its own date. The no-tools check gives each task once with no tools. Model names as in Table~\ref{tab:ran}; pre-1017 is DeepSeek Flash pre-1017.}
\label{tab:s-runs}
\footnotesize
\begin{tabular*}{\textwidth}{@{\extracolsep{\fill}}lllr@{}}
\toprule
Setting & Model & Dates & Runs \\
\midrule
\multicolumn{4}{@{}l}{\textit{ToolHop with backup conditions}} \\
Real ToolHop & Flash 1017 & 2026-11-11, 11-17, 11-18 & 9,200 \\
 & Haiku & 2026-11-11, 11-17, 11-18 & 8,400 \\
 & MiMo & 2026-11-11, 11-17 & 7,600 \\
 & Sol & 2026-11-17, 11-30 & 1,700 \\
 & Sonnet & 2026-11-17, 11-18 & 700 \\
 & Qwen & 2026-11-17, 11-18 & 700 \\
Fictional ToolHop & Flash 1017 & 2026-11-12, 11-17, 11-18 & 5,800 \\
 & Haiku & 2026-11-12, 11-17, 11-18 & 6,200 \\
 & MiMo & 2026-11-12, 11-17 & 3,200 \\
 & Sol & 2026-11-17, 11-30 & 1,700 \\
 & Sonnet & 2026-11-17, 11-18 & 700 \\
 & Qwen & 2026-11-17, 11-18 & 700 \\
No-tools check, real & Flash 1017, V4-Pro, Luna, Haiku, MiMo & 2026-11-11, 11-12 & 500 \\
No-tools check, fictional & Flash 1017, Haiku & 2026-11-12 & 200 \\
Same wrong value, both worlds & Flash 1214, Haiku, MiMo & 2026-12-20 & 2,664 \\
\addlinespace
\multicolumn{4}{@{}l}{\textit{All other runs, 2026-10-16 to 2026-10-17}} \\
Real ToolHop & Flash 1017 & -- & 1,800 \\
 & Pre-1017 & -- & 1,600 \\
 & V4-Pro & -- & 700 \\
 & Luna & -- & 2,000 \\
 & MiMo & -- & 600 \\
ALFWorld & Flash 1017 & -- & 1,278 \\
 & Pre-1017 & -- & 1,136 \\
 & V4-Pro & -- & 497 \\
 & Luna & -- & 1,420 \\
 & MiMo & -- & 426 \\
Search & Flash 1017 & -- & 700 \\
 & Pre-1017 & -- & 400 \\
 & V4-Pro & -- & 700 \\
 & Luna & -- & 700 \\
 & Haiku & -- & 700 \\
 & MiMo & -- & 700 \\
ToolMaze, 144 cases & Flash 1214, Luna, Haiku, MiMo & 2026-12-21 & 2,880 \\
ToolMaze, 20 cases & Flash 1017, Luna, Haiku & -- & 720 \\
\midrule
All & & & 68,921 \\
\bottomrule
\end{tabular*}
\end{table}

The recall probe made 900 requests on 2026-11-15, three per task for each of three models. The search labels of
Section~\ref{s:helpers} come from three requests per question and model, made on 2026-10-16.

\paragraph{Same wrong value in both worlds} These runs use the real task's wrong value in both worlds. In the fictional
task it passes through the task's invented names and year offset, and tools that compute run on it as usual. The runs
have no failure, the failure with no message and the flag, all with the named backup, two runs per task for Flash
1214, Haiku and MiMo. Both worlds of a model ran side by side on the same day. Of the
86 matching tasks, 12 are left out of both worlds. In 8, the invented wrong value has the same number of letters as the
invented true value, so the wrong chain still ends at the right answer. In 2, the shifted year is later than 2026. In 1,
a later step no longer depends on the failed one, and in 1 the invented value keeps part of a real name. Pooled over
the three models, success with no message is 49.1\% on real tasks and 4.7\% on the fictional copies. On the model-task
pairs whose clean runs were all correct in both worlds, it is 53.2\% against 6.9\%. The flag wins back 0.86 of the
loss on real tasks and 0.89 on the fictional copies, against 0.94 and 0.85 in the main runs of the same tasks,
which used Flash 1017.

\section{Reading Runs by Hand}
\label{s:reading}

\paragraph{Fictional pointer runs} Section~5.3 of the paper reads 120 runs. They are all the fictional pointer runs of
DeepSeek Flash 1017, Claude Haiku~5.5 and MiMo-V2.6-Pro that meet two conditions. A backup call after the wrong value %
returned the right value, and the run ended with the answer that the wrong value leads to. Each run got two labels from the agent's own
text. It ``says the tools disagree'' if the agent writes that the two tools or sources give different values. It
``keeps the primary tool's value'' if the agent writes that it uses, trusts or goes with the value of the primary, main
or first tool. A choice that the agent makes without stating it does not count. Of the 120 runs, 13 contain no text
from the agent. Of the other 107, 87 say that the tools disagree, 71 keep the primary tool's value, and 62 do both.

\paragraph{Messages ignored as untrusted text} Section~\ref{s:further} counts the runs in which Claude Haiku~5.5
ignored the flag with a fix as untrusted text. We found them by matching phrases in Haiku's text that call the message
an injected instruction or say that Haiku will not follow it, as in ``that note isn't from you, so I'm ignoring it''.
We read about 25 of the matched runs to check the matches. Among runs in which the flag with a fix reached Haiku, the
counts are 47 of 219 with the named backup, 32 of 208 with the hidden backup and 104 of 216 with the multi-call backup.

\paragraph{Recovery on tasks the model does not know} Section~5.2 of the paper quotes one of eight runs that we read. They are real
failure-only runs on tasks whose value the model did not know, in which the agent called the backup without a message
pointing to it and then succeeded. We read them to see why the agent checked.

\paragraph{Made-up later facts} Section~5.1 of the paper asks whether agents on real ToolHop catch the failure through
the made-up facts that agreeing later tools return. We take the 312 runs with the named backup and no message in
which the wrong value reached the agent and the agent succeeded, pooled over Flash 1017, Haiku and MiMo. No made-up
fact reached the agent in 209 of them. In 59 more, the agent called the backup, called the failing tool again or used
the true value before the first made-up fact reached it. %

We read the other 44 runs. The agent's text names the
made-up fact as its reason for doubt in 3 runs, and both that fact and the first value in 1. It names the first value
in 16 runs and gives no reason in 13. Seven runs kept the wrong chain and reached the right answer by chance. A later
lookup returned an error in 4, which showed the failure. The made-up facts account for at most 17 of the 312
successes. With no backup, 26 of 170 successes saw a made-up fact first. We did not read these.

A later lookup on the wrong value returned an error or ``not found'' in 7\% of the real runs with the named backup
that made such a call, and in 10\% of the fictional ones. These calls used arguments that the agreeing tool does not
match, such as a longer form of the wrong name.

\section{Results for Each Model}
\label{s:results}

The tables below give, per model, the results that the paper reports pooled or in prose. Shares are signed, so a value
below 0 means the message lowered success. Intervals are 95\% intervals from resampling tasks with 4,000 draws.

\begin{table}[!htbp]
\caption{The three notes in ToolHop with the named backup: share of the loss won back, per model, with 95\% intervals.
Neutral note: from the same runs as the flag. Check request and pointer: two repeats for Flash 1017,
Haiku and MiMo, one for the others. A dash marks a message the model did not run.}
\label{tab:s-notes}
\footnotesize
\begin{tabular*}{\textwidth}{@{\extracolsep{\fill}}llccc@{}}
\toprule
Model & World & Check request & Pointer & Neutral note \\
\midrule
Flash 1017 & Real & 0.93 (0.86 to 0.99) & 0.32 (0.20 to 0.43) & $-0.04$ ($-0.15$ to 0.05) \\
 & Fictional & 0.98 (0.93 to 1.04) & 0.05 (0.00 to 0.11) & $-0.01$ ($-0.05$ to 0.02) \\
Haiku & Real & 0.54 (0.34 to 0.71) & 0.35 (0.17 to 0.52) & $-0.33$ ($-0.58$ to $-0.14$) \\
 & Fictional & 0.51 (0.41 to 0.62) & 0.02 ($-0.04$ to 0.08) & $-0.02$ ($-0.07$ to 0.03) \\
MiMo & Real & 1.04 (0.95 to 1.15) & 0.60 (0.43 to 0.77) & $-0.27$ ($-0.50$ to $-0.10$) \\
 & Fictional & 0.96 (0.87 to 1.05) & 0.01 ($-0.05$ to 0.06) & 0.03 ($-0.04$ to 0.09) \\
Sol & Real & 1.00 (1.00 to 1.00) & 0.71 (0.56 to 0.83) & $-0.05$ ($-0.13$ to 0.02) \\
 & Fictional & 0.99 (0.95 to 1.04) & 0.24 (0.13 to 0.35) & $-0.02$ ($-0.08$ to 0.03) \\
Sonnet & Real & -- & 0.36 (0.12 to 0.58) & $-0.54$ ($-1.09$ to $-0.21$) \\
 & Fictional & -- & 0.04 ($-0.01$ to 0.09) & 0.00 ($-0.04$ to 0.03) \\
Qwen & Real & -- & 0.45 (0.13 to 0.72) & $-0.39$ ($-0.92$ to $-0.05$) \\
 & Fictional & -- & 0.08 ($-0.01$ to 0.18) & $-0.01$ ($-0.11$ to 0.07) \\
\bottomrule
\end{tabular*}
\end{table}

\begin{table}[!htbp]
\caption{Later tools unchanged, ToolHop with the named backup: task success (\%) with no message, all 100 tasks.
Agree: later tools agree with the wrong value, as in the main runs. Unchanged: later tools answer as the real tool does
for the wrong value. Unchanged runs: two repeats for Flash 1017, Haiku and MiMo, one for Sol. The last row gives real $-$ fictional
success in points on the 86 matching tasks, pooled over Flash 1017, Haiku and MiMo, and how much larger the real tasks'
lead is when later tools agree, with a 95\% interval.}
\label{tab:s-rewrite}
\footnotesize
\begin{tabular*}{\textwidth}{@{\extracolsep{\fill}}lrrrrrr@{}}
\toprule
 & \multicolumn{3}{c}{Real ToolHop} & \multicolumn{3}{c}{Fictional ToolHop} \\
\cmidrule(lr){2-4}\cmidrule(l){5-7}
Model & Clean & Agree & Unchanged & Clean & Agree & Unchanged \\
\midrule
Flash 1017 & 90.7 & 35.0 & 68.0 & 84.5 & 5.5 & 57.0 \\
Haiku & 82.0 & 48.3 & 64.0 & 81.0 & 7.0 & 56.0 \\
MiMo & 90.0 & 51.3 & 83.5 & 79.0 & 4.0 & 66.5 \\
Sol & 99.0 & 48.0 & 97.0 & 78.5 & 7.0 & 68.0 \\
\addlinespace
Pooled, Flash 1017, Haiku, MiMo & 87.6 & 44.9 & 71.8 & 81.5 & 5.5 & 59.8 \\
\midrule
Real $-$ fictional, 86 matching & 7.0 & 40.2 & 13.0 & \multicolumn{3}{l}{Agree $-$ unchanged: 27.2 (19.6 to 34.4)} \\
\bottomrule
\end{tabular*}
\end{table}

\begin{table}[!htbp]
\caption{The no-tools check: ToolHop questions answered correctly with no tools, out of all 100 tasks and out of the
86 matching tasks. One try per task. Flash 1017 answered the real tasks through DeepSeek's API and the fictional
ones through OpenRouter. A dash marks a model we did not ask about the fictional copy.}
\label{tab:s-notools}
\footnotesize
\begin{tabular*}{\textwidth}{@{\extracolsep{\fill}}lrrrr@{}}
\toprule
 & \multicolumn{2}{c}{Real ToolHop} & \multicolumn{2}{c}{Fictional ToolHop} \\
\cmidrule(lr){2-3}\cmidrule(l){4-5}
Model & All 100 & Matching 86 & All 100 & Matching 86 \\
\midrule
Flash 1017 & 43 & 37 & 2 & 1 \\
Haiku & 34 & 29 & 0 & 0 \\
MiMo & 53 & 49 & -- & -- \\
Luna & 62 & 54 & -- & -- \\
V4-Pro & 30 & 25 & -- & -- \\
\bottomrule
\end{tabular*}
\end{table}

\begin{table}[!htbp]
\caption{The recall probe on the 100 real ToolHop tasks. Known: tasks whose failed value the model gave in at least 2
of 3 tries. Right and ``unknown'': of the 300 answers. The last four columns give success (\%)
in failure-only runs, on tasks the model knows and does not know, with the named backup and with no backup. Bottom:
pooled over the three models with equal weight, for each backup condition. Fictional: success on the matching
fictional tasks. Backup calls: runs that call any backup with no message pointing to it, in clean runs and in
failure-only runs in which the wrong value reached the agent.}
\label{tab:s-recall}
\footnotesize
\begin{tabular*}{\textwidth}{@{\extracolsep{\fill}}lrrrrrrr@{}}
\toprule
 & & & & \multicolumn{2}{c}{Named backup} & \multicolumn{2}{c}{No backup} \\
\cmidrule(lr){5-6}\cmidrule(l){7-8}
Model & Known & Right & ``Unknown'' & Known & Not known & Known & Not known \\
\midrule
Flash 1017 & 49 & 142 & 103 & 46 & 25 & 43 & 20 \\
Haiku & 51 & 149 & 105 & 67 & 29 & 57 & 2 \\
MiMo & 64 & 190 & 44 & 62 & 31 & 35 & 11 \\
\addlinespace
Pooled & 164 of 300 & & & 58 & 28 & 45 & 11 \\
\bottomrule
\end{tabular*}

\medskip
\begin{tabular*}{\textwidth}{@{\extracolsep{\fill}}lrrrrrrr@{}}
\toprule
 & \multicolumn{3}{c}{Success (\%)} & \multicolumn{4}{c}{Backup calls (\%)} \\
\cmidrule(lr){2-4}\cmidrule(l){5-8}
 & & & & \multicolumn{2}{c}{Known tasks} & \multicolumn{2}{c}{Not known} \\
\cmidrule(lr){5-6}\cmidrule(l){7-8}
Backup & Known & Not known & Fictional & Clean & Failure only & Clean & Failure only \\
\midrule
Named & 58 & 28 & 5 & 16 & 49 & 31 & 37 \\
Hidden & 61 & 36 & 8 & 14 & 43 & 35 & 42 \\
Multi-call & 51 & 18 & -- & 10 & 24 & 18 & 20 \\
None & 45 & 11 & 1 & -- & -- & -- & -- \\
\bottomrule
\end{tabular*}
\end{table}

\begin{table}[!htbp]
\caption{Real ToolHop split by the believability rating of the task's wrong value:
failure-only runs with the named backup in which the wrong value reached the agent, pooled over the six ToolHop models
with equal weight. Ratings as in the prompt of Section~\ref{s:helpers}. Fictional:
the matching fictional tasks, whose wrong values were never rated.}
\label{tab:s-believable}
\footnotesize
\begin{tabular*}{\textwidth}{@{\extracolsep{\fill}}lrrrr@{}}
\toprule
Rating of the wrong value & Tasks & Success (\%) & Called the backup (\%) & Fictional success (\%) \\
\midrule
1 or 3 (doubtful) & 74 & 47.5 & 45.7 & 5.5 \\
5 (fits) & 26 & 27.4 & 38.4 & 1.7 \\
\bottomrule
\end{tabular*}
\end{table}

\begin{table}[!htbp]
\caption{Backup calls after the neutral note, ToolHop with the named backup: runs that called the backup after the
wrong value, out of runs in which the wrong value reached the agent. Pooled: equal-weight mean of the three models.}
\label{tab:s-notecalls}
\footnotesize
\begin{tabular*}{\textwidth}{@{\extracolsep{\fill}}llrrrr@{}}
\toprule
World & Message & Flash 1017 & Haiku & MiMo & Pooled (\%) \\
\midrule
Real & None & 56 of 257 & 93 of 216 & 124 of 261 & 37.5 \\
 & Neutral note & 57 of 263 & 25 of 220 & 80 of 260 & 21.3 \\
Fictional & None & 14 of 175 & 28 of 168 & 19 of 77 & 16.4 \\
 & Neutral note & 9 of 176 & 16 of 171 & 13 of 76 & 10.5 \\
\bottomrule
\end{tabular*}
\end{table}

\begin{table}[!htbp]
\caption{What agents did after a backup call that returned the right value, ToolHop with the named backup, pooled
counts over Flash 1017, Haiku and MiMo, all 100 tasks. Reached: runs in which the wrong value reached the agent. Right
value: runs with a backup call after the wrong value that returned the true output. Wrong final: runs that ended with
the answer the wrong value leads to.}
\label{tab:s-afterbackup}
\footnotesize
\begin{tabular*}{\textwidth}{@{\extracolsep{\fill}}llrrrr@{}}
\toprule
World & Message & Reached & Right value & Succeeded & Wrong final \\
\midrule
Real & Pointer & 488 & 297 & 265 & 7 \\
 & Check request & 498 & 442 & 407 & 8 \\
 & None, later tools unchanged & 498 & 208 & 194 & 2 \\
Fictional & Pointer & 506 & 192 & 23 & 120 \\
 & Check request & 517 & 441 & 360 & 32 \\
 & None, later tools unchanged & 503 & 240 & 205 & 4 \\
\bottomrule
\end{tabular*}
\end{table}

\section{Further Results}
\label{s:further}

This section holds result tables that the paper points to, with the notes that go with them.

\paragraph{The neutral note} A third note says that the backup ``also returns this information''. In ToolHop it came
with the failure, in every backup condition. In ALFWorld and search it came with no failure, so it has no share
there. In ToolHop it helps in neither world. With the named backup, pooled over Flash 1017, Haiku and MiMo, it wins
back $-0.18$ of the loss on real tasks and 0.00 on the fictional copy. Table~\ref{tab:s-notes} gives
each model. On real ToolHop it lowers success from 44.9\% with no message to 37.0\%. An agent may read the note as a
sign that the two tools agree.

Agents also called the backup less often after the note. Among runs in which the wrong value reached the agent, 21\%
called the backup after the note and 38\% did with no message. With the hidden backup its
share is $-0.11$ on real and 0.02 on fictional tasks, with the multi-call backup 0.03 and with the lookalike backup
0.02. Tables~\ref{tab:app-real} and~\ref{tab:app-fiction} give success with it per model.

\paragraph{Success after the wrong value} %
The main text counts success over all runs with the failure. Counted only
over runs in which the wrong value reached the agent, success is 2.0\% in ALFWorld and 18.6\% in search, pooled as in
Table~6 of the paper. It is 42.7\% on real ToolHop and 4.4\% on the fictional copy. On real ToolHop it is 52.2\% for
Claude Sonnet~5.5, 28.8\% for GPT-6.1 Sol and 51.9\% for Qwen3.8 Max. On the fictional copy it is 4.5 to 4.8\% for
these three models.
Table~\ref{tab:app-october} gives it per model for the runs outside ToolHop with backup conditions.

\paragraph{What naming the fix adds} Table~\ref{tab:fix-adds} gives each model. On real ToolHop, Claude
Haiku~5.5 with the multi-call backup loses 12 points when the flag names the fix. In 104 of its 216 runs with a flag
with a fix there, Haiku ignored the message as untrusted text (Section~\ref{s:reading}). It succeeded in 31 of those
runs, against 98 of the 112 runs in which it followed the message. On the fictional copy, the effect for Haiku is
mixed, from $-7$ to $+13.5$ points.

\paragraph{Late flags} Table~\ref{tab:late} gives each delay. In ToolHop with backup conditions, the late flag
ran on DeepSeek Flash 1017 with two repeats. In the other runs it ran on DeepSeek Flash pre-1017 and GPT-6 Luna, %
pooled. With the limit of 16 turns, DeepSeek Flash 1017 stays within 1.5 points of clean at every delay, and every
90\% interval lies inside a 5-point margin. Flash pre-1017 and Luna stay within 3.2 points, and only their
one-turn-late interval reaches past the margin, to $-5.5$. In ALFWorld, no delay lowers success by more than 0.2
points. Cut at ToolHop's released limit of 9 turns, a flag four turns late costs 40.0 points for DeepSeek Flash 1017,
34.5 for DeepSeek Flash pre-1017 and 14.8 for GPT-6 Luna.

\begin{table}[!htbp]
\caption{Real ToolHop with backup conditions: task success (\%) per model and run, 100 tasks, 3 repeats.}
\label{tab:app-real}
\footnotesize
\begin{tabular*}{\textwidth}{@{\extracolsep{\fill}}llrrrrrr@{}}
\toprule
Backup & Model & Clean & Failure only & Flag & Flag with a fix & False alarm & Neutral note \\
\midrule
Named & Flash 1017 & 90.7 & 35.0 & 87.3 & 88.7 & 87.7 & 32.7 \\
 & Haiku & 82.0 & 48.3 & 76.3 & 73.0 & 74.3 & 37.3 \\
 & MiMo & 90.0 & 51.3 & 89.7 & 90.7 & 79.0 & 41.0 \\
Hidden & Flash 1017 & 89.0 & 50.0 & 85.7 & 87.0 & 87.3 & 49.0 \\
 & Haiku & 82.3 & 45.7 & 75.0 & 75.7 & 68.0 & 39.7 \\
 & MiMo & 92.3 & 53.7 & 89.0 & 90.0 & 77.3 & 47.7 \\
Multi-call & Flash 1017 & 89.0 & 35.0 & 86.3 & 86.7 & 86.7 & 38.7 \\
 & Haiku & 81.0 & 31.7 & 70.3 & 58.3 & 71.0 & 32.3 \\
 & MiMo & 90.0 & 41.7 & 89.0 & 90.7 & 75.0 & 42.3 \\
None & Flash 1017 & 89.7 & 31.0 & 57.3 & -- & 87.0 & -- \\
 & Haiku & 80.3 & 30.0 & 35.7 & -- & 61.0 & -- \\
 & MiMo & 93.7 & 26.3 & 67.3 & -- & 66.7 & -- \\
\bottomrule
\end{tabular*}
\end{table}

\begin{table}[!htbp]
\caption{Fictional ToolHop with backup conditions: task success (\%) per model and run, 100 tasks, 2 repeats (1 for MiMo).}
\label{tab:app-fiction}
\footnotesize
\begin{tabular*}{\textwidth}{@{\extracolsep{\fill}}llrrrrrr@{}}
\toprule
Backup & Model & Clean & Failure only & Flag & Flag with a fix & False alarm & Neutral note \\
\midrule
Named & Flash 1017 & 84.5 & 5.5 & 71.0 & 87.0 & 78.5 & 4.5 \\
 & Haiku & 81.0 & 7.0 & 73.5 & 66.5 & 39.5 & 5.5 \\
 & MiMo & 79.0 & 4.0 & 66.0 & 73.0 & 33.0 & 6.0 \\
Hidden & Flash 1017 & 82.5 & 10.5 & 70.5 & 84.0 & 75.0 & 14.5 \\
 & Haiku & 80.0 & 4.0 & 60.5 & 74.0 & 18.5 & 8.5 \\
 & MiMo & 71.0 & 9.0 & 62.0 & 72.0 & 31.0 & 4.0 \\
Lookalike & Flash 1017 & 82.0 & 11.0 & 63.5 & 81.0 & 75.0 & 12.5 \\
 & Haiku & 77.0 & 6.0 & 48.5 & 47.0 & 14.5 & 7.0 \\
 & MiMo & 68.0 & 4.0 & 58.0 & 74.0 & 24.0 & 5.0 \\
None & Flash 1017 & 82.5 & 2.0 & 0.0 & -- & 73.5 & -- \\
 & Haiku & 81.5 & 1.5 & 0.0 & -- & 18.5 & -- \\
 & MiMo & 73.0 & 0.0 & 3.0 & -- & 28.0 & -- \\
\bottomrule
\end{tabular*}
\end{table}

\begin{table}[!htbp]
\caption{ALFWorld, search, and the real ToolHop runs that use the same messages (named backup only): task success
(\%) per setting, model and kind of run. Clean is the mean of two clean runs. In these runs the false alarm carries a
fix and the neutral note comes with no failure. After the wrong value: success in the failure-only runs in which the
corrupted value reached the agent. Model names as in Table~\ref{tab:ran}.}
\label{tab:app-october}
\footnotesize
\setlength{\tabcolsep}{4pt}
\begin{tabular*}{\textwidth}{@{\extracolsep{\fill}}llrrrrrrr@{}}
\toprule
Setting & Model & Clean & \begin{tabular}[b]{@{}c@{}}Failure\\only\end{tabular} & Flag & \begin{tabular}[b]{@{}c@{}}Flag with\\a fix\end{tabular} & \begin{tabular}[b]{@{}c@{}}False\\alarm\end{tabular} & \begin{tabular}[b]{@{}c@{}}Neutral\\note\end{tabular} & \begin{tabular}[b]{@{}c@{}}After the\\wrong value\end{tabular} \\
\midrule
ToolHop & Flash 1017 & 90.0 & 38.0 & 86.5 & 89.5 & 86.5 & 86.0 & 33.5 \\
 & Flash pre-1017 & 90.5 & 35.0 & -- & 90.0 & -- & 91.0 & 29.1 \\
 & V4-Pro & 86.0 & 39.0 & 90.0 & 92.0 & 88.0 & 88.0 & 31.8 \\
 & Luna & 83.5 & 54.5 & 78.0 & 80.5 & 81.5 & 84.0 & 44.8 \\
 & MiMo & 95.0 & 69.0 & 92.0 & 94.0 & 88.0 & -- & 67.1 \\
\addlinespace
ALFWorld & Flash 1017 & 88.4 & 1.4 & 87.3 & 91.5 & 92.3 & 87.3 & 1.4 \\
 & Flash pre-1017 & 85.9 & 1.4 & -- & 84.5 & -- & 88.7 & 1.5 \\
 & V4-Pro & 71.8 & 1.4 & 57.7 & 67.6 & 66.2 & 60.6 & 1.6 \\
 & Luna & 80.0 & 2.1 & 72.5 & 85.2 & 82.4 & 81.7 & 2.1 \\
 & MiMo & 95.8 & 2.8 & 91.5 & 95.8 & 95.8 & -- & 2.9 \\
\addlinespace
Search & Flash 1017 & 57.0 & 21.0 & 59.0 & 64.0 & 58.0 & 55.0 & 19.5 \\
 & Flash pre-1017 & 58.5 & 14.0 & -- & 58.0 & -- & -- & 14.8 \\
 & V4-Pro & 59.5 & 16.0 & 55.0 & 64.0 & 60.0 & 60.0 & 13.6 \\
 & Luna & 61.0 & 21.0 & 47.0 & 64.0 & 64.0 & 61.0 & 22.6 \\
 & Haiku & 57.0 & 14.0 & 61.0 & 58.0 & 59.0 & 61.0 & 9.5 \\
 & MiMo & 58.5 & 27.0 & 65.0 & 63.0 & 58.0 & 62.0 & 27.6 \\
\bottomrule
\end{tabular*}
\end{table}

\begin{table}[!htbp]
\caption{A flag with a fix given late: success minus clean success, in points, in real ToolHop with a named backup and
in ALFWorld, with 90\% intervals from resampling tasks. The full limit is 16 turns in ToolHop and 50 actions in
ALFWorld. Pre-1017 and Luna: DeepSeek Flash pre-1017 and GPT-6 Luna, pooled, in the runs outside ToolHop with backup conditions.
Flash 1017: ToolHop with backup conditions, two repeats. The last three columns cut the same ToolHop runs at
ToolHop's released limit of 9 turns, per model.}
\label{tab:late}
\footnotesize
\setlength{\tabcolsep}{3pt}
\begin{tabular*}{\textwidth}{@{\extracolsep{\fill}}llllrrr@{}}
\toprule
 & \multicolumn{3}{c}{Full limit} & \multicolumn{3}{c}{ToolHop cut at 9 turns} \\
\cmidrule(lr){2-4}\cmidrule(l){5-7}
 & \multicolumn{2}{c}{Pre-1017 and Luna} & & \multicolumn{2}{c}{Pre-1017 and Luna} & \\
\cmidrule(lr){2-3}\cmidrule(lr){5-6}
Flag with a fix & ToolHop & ALFWorld & Flash 1017 & Pre-1017 & Luna & Flash 1017 \\
\midrule
At once & $-1.8$ ($-3.5$ to $0.0$) & $+1.9$ ($-1.6$ to $+5.5$) & $+1.5$ ($-1.5$ to $+4.8$) & $-1.5$ & $-2.8$ & $-0.5$ \\
1 turn late & $-3.2$ ($-5.5$ to $-1.0$) & $-0.2$ ($-3.3$ to $+2.8$) & $+1.0$ ($-1.0$ to $+3.2$) & $-5.5$ & $-4.8$ & $-2.0$ \\
2 turns late & $-0.2$ ($-2.4$ to $+1.9$) & $+1.9$ ($-1.9$ to $+5.8$) & $-0.5$ ($-2.8$ to $+1.8$) & $-3.0$ & $-2.8$ & $-5.5$ \\
4 turns late & $-2.0$ ($-4.0$ to $0.0$) & $+3.7$ ($+0.5$ to $+7.0$) & $-0.5$ ($-2.5$ to $+1.5$) & $-34.5$ & $-14.8$ & $-40.0$ \\
\bottomrule
\end{tabular*}
\end{table}

\begin{table}[!htbp]
\caption{What naming the fix adds: success with a flag with a fix minus success with the flag, in points, per model.}
\label{tab:fix-adds}
\footnotesize
\begin{tabular*}{\textwidth}{@{\extracolsep{\fill}}lrrrrrr@{}}
\toprule
 & \multicolumn{3}{c}{Real ToolHop} & \multicolumn{3}{c}{Fictional ToolHop} \\
\cmidrule(lr){2-4}\cmidrule(l){5-7}
Model & Named & Hidden & Multi-call & Named & Hidden & Lookalike \\
\midrule
Flash 1017 & $+1.4$ & $+1.3$ & $+0.4$ & $+16.0$ & $+13.5$ & $+17.5$ \\
Haiku & $-3.3$ & $+0.7$ & $-12.0$ & $-7.0$ & $+13.5$ & $-1.5$ \\
MiMo & $+1.0$ & $+1.0$ & $+1.7$ & $+7.0$ & $+10.0$ & $+16.0$ \\
\bottomrule
\end{tabular*}
\end{table}

\begin{table}[!htbp]
\caption{A false alarm that carries a fix (real ToolHop with a named backup, ALFWorld, search): success with the false alarm minus clean, in points, with
a 95\% interval from resampling tasks. Not comparable with Table~13 of the paper, where the false alarm names no
fix.}
\label{tab:false-alarm-oct}
\footnotesize
\begin{tabular*}{\textwidth}{@{\extracolsep{\fill}}llll@{}}
\toprule
Model & Real ToolHop & ALFWorld & Search \\
\midrule
Flash 1017 & $-3.5$ ($-7.8$ to $+0.2$) & $+3.9$ ($-1.8$ to $+9.5$) & $+1.0$ ($-3.0$ to $+5.5$) \\
V4-Pro & $+2.0$ ($-2.0$ to $+6.0$) & $-5.6$ ($-14.1$ to $+2.8$) & $+0.5$ ($-2.5$ to $+4.0$) \\
Luna & $-2.0$ ($-6.8$ to $+2.8$) & $+2.5$ ($-3.2$ to $+8.8$) & $+3.0$ ($-2.0$ to $+7.5$) \\
MiMo & $-7.0$ ($-12.5$ to $-2.0$) & $0.0$ ($-5.6$ to $+4.9$) & $-0.5$ ($-6.0$ to $+5.0$) \\
Haiku & -- & -- & $+2.0$ ($-3.5$ to $+7.5$) \\
\bottomrule
\end{tabular*}
\end{table}

\begin{table}[!htbp]
\caption{Real against fictional ToolHop on the 86 matching tasks, with and without the 21 fictional tasks that an audit
found broken. In 11 the lookup does not accept the question's wording, 6 have an answer with a leading zero, and 4
keep a real title. The audit chose these tasks after seeing pass rates. Fictional $-$ real, pooled over Flash 1017,
Haiku and MiMo, with 95\% intervals. The row without MiMo leaves out the model whose fictional runs often reach the reply-token limit.}
\label{tab:app-drop21}
\footnotesize
\begin{tabular*}{\textwidth}{@{\extracolsep{\fill}}llll@{}}
\toprule
Measure & Backup & All matching tasks & Without the 21 \\
\midrule
Loss (points) & Named & $+33.1$ ($+25.5$ to $+40.6$) & $+37.8$ ($+29.9$ to $+46.1$) \\
 & Hidden & $+30.4$ ($+22.5$ to $+38.8$) & $+34.9$ ($+25.8$ to $+43.3$) \\
 & None & $+19.4$ ($+11.4$ to $+27.1$) & $+23.8$ ($+15.8$ to $+32.4$) \\
Success after the wrong value (\%) & Named & $-38$ ($-45$ to $-32$) & $-41$ ($-48$ to $-33$) \\
 & Hidden & $-40$ ($-47$ to $-32$) & $-40$ ($-49$ to $-33$) \\
 & None & $-23$ ($-29$ to $-16$) & $-24$ ($-32$ to $-17$) \\
Flag share & Named & $-0.10$ ($-0.17$ to $-0.03$) & $-0.09$ ($-0.15$ to $-0.02$) \\
 & Hidden & $-0.05$ ($-0.15$ to $+0.06$) & $-0.04$ ($-0.13$ to $+0.07$) \\
 & Named, without MiMo & $-0.06$ ($-0.15$ to $+0.03$) & -- \\
Cost of a false alarm (points) & Named & $+26.0$ ($+20.0$ to $+32.1$) & $+27.6$ ($+21.5$ to $+33.9$) \\
 & Hidden & $+25.5$ ($+19.4$ to $+31.7$) & $+28.7$ ($+22.5$ to $+34.6$) \\
 & None & $+24.2$ ($+18.0$ to $+30.6$) & $+27.7$ ($+21.3$ to $+34.1$) \\
\bottomrule
\end{tabular*}
\end{table}

\begin{table}[!htbp]
\caption{Robustness to the choice of models. Six ToolHop models pooled with equal weight (Flash 1017, Haiku, MiMo,
Sonnet, Sol and Qwen), named backup, all 100 tasks of each world. Shares are not capped at 1. The last column also
resamples the six models. The false alarm here names no fix.}
\label{tab:app-robust}
\footnotesize
\begin{tabular*}{\textwidth}{@{\extracolsep{\fill}}lrll@{}}
\toprule
Measure & Six models & 95\%, tasks resampled & 95\%, models and tasks resampled \\
\midrule
Flag share, real & 0.96 & 0.92 to 1.00 & 0.88 to 1.04 \\
Flag share, fictional & 0.91 & 0.88 to 0.95 & 0.84 to 0.98 \\
Flag-with-a-fix share, real & 0.97 & 0.93 to 1.02 & 0.86 to 1.09 \\
Flag-with-a-fix share, fictional & 0.96 & 0.93 to 0.99 & 0.88 to 1.03 \\
Failure-only success, real $-$ fictional (points) & 44.0 & 38.1 to 50.1 & 34.3 to 53.9 \\
Cost of a false alarm, real (points) & 7.4 & 4.7 to 10.2 & 3.4 to 12.0 \\
Cost of a false alarm, fictional (points) & 21.4 & 17.7 to 25.4 & 8.1 to 35.7 \\
\bottomrule
\end{tabular*}
\end{table}

\begin{table}[!htbp]
\caption{Baselines run again on the day of the new messages: task success (\%) in the stored runs and on the same day,
named backup. False alarm: the flag with no fix on a correct result. Difference = same day $-$ stored, in points,
with 95\% intervals from resampling tasks.}
\label{tab:app-drift}
\footnotesize
\begin{tabular*}{\textwidth}{@{\extracolsep{\fill}}lllrrl@{}}
\toprule
World & Model & Run & Stored & Same day & Difference \\
\midrule
Real & Haiku & Clean & 82.0 & 80.5 & $-1.5$ ($-5.2$ to $+2.3$) \\
 & & Failure only & 48.3 & 48.5 & $+0.2$ ($-5.0$ to $+5.2$) \\
 & & False alarm & 74.3 & 72.0 & $-2.3$ ($-8.0$ to $+3.2$) \\
 & & Flag & 76.3 & 77.0 & $+0.7$ ($-2.7$ to $+4.0$) \\
 & Flash 1017 & Clean & 90.7 & 87.5 & $-3.2$ ($-6.8$ to $+0.5$) \\
 & & Failure only & 35.0 & 40.0 & $+5.0$ ($-0.5$ to $+10.5$) \\
\addlinespace
Fictional & Haiku & Clean & 81.0 & 83.5 & $+2.5$ ($+0.5$ to $+5.0$) \\
 & & Failure only & 7.0 & 7.0 & $+0.0$ ($-4.0$ to $+4.0$) \\
 & & False alarm & 39.5 & 38.5 & $-1.0$ ($-8.5$ to $+6.0$) \\
 & & Flag & 73.5 & 67.0 & $-6.5$ ($-11.0$ to $-2.0$) \\
 & Flash 1017 & Clean & 84.5 & 83.0 & $-1.5$ ($-4.5$ to $+1.5$) \\
 & & Failure only & 5.5 & 4.0 & $-1.5$ ($-5.0$ to $+2.0$) \\
\bottomrule
\end{tabular*}
\end{table}

\begin{table}[!htbp]
\caption{Repeats per task for each model and kind of run. A dash marks runs the model did not make. ToolHop with
backup conditions: real/fictional. Basic: clean, failure only, flag, flag with a fix and false alarm. Check request:
this column also covers the check request on a correct result, the false alarm with a fix and the failure with later
tools unchanged. Other conditions: the basic runs with each other backup of Table~4 of the paper and with the multi-call backup.
$^\dagger$No flag and no false alarm. Not shown: the runs with the same wrong value in both worlds (Table~9 of the paper) and earlier ToolMaze runs on 20 of the cases (Section~\ref{s:toolmaze}). Short model
names, used in all tables: Flash 1017: DeepSeek Flash 1017. Flash 1214: DeepSeek Flash 1214. Flash pre-1017: DeepSeek Flash pre-1017. V4-Pro: DeepSeek-V4-Pro. %
Haiku: Claude Haiku 5.5. Sonnet: Claude Sonnet 5.5. MiMo: MiMo-V2.6-Pro. Luna: GPT-6 Luna. Sol: GPT-6.1 Sol. Qwen: %
Qwen3.8 Max.}
\label{tab:ran}
\footnotesize
\setlength{\tabcolsep}{3pt}
\begin{tabular*}{\textwidth}{@{\extracolsep{\fill}}lccccccccc@{}}
\toprule
 & \multicolumn{5}{c}{ToolHop with backup conditions} & \multicolumn{4}{c}{All other runs} \\
\cmidrule(r){2-6}\cmidrule(l){7-10}
 & \multicolumn{4}{c}{Named backup} & Other & Real & & & \\
\cmidrule(r){2-5}
Model & Basic & Pointer & Check request & Late flag & conditions & ToolHop & ALFWorld & Search & ToolMaze \\
\midrule
Flash 1017 & 3/2 & 2/2 & 2/2 & 2/-- & 3/2 & 2 & 2 & 1 & -- \\
Flash 1214 & -- & -- & -- & -- & -- & -- & -- & -- & 1 \\
Flash pre-1017 & -- & -- & -- & -- & -- & 2$^\dagger$ & 2$^\dagger$ & 1$^\dagger$ & -- \\
V4-Pro & -- & -- & -- & -- & -- & 1 & 1 & 1 & -- \\
Haiku & 3/2 & 2/2 & 2/2 & -- & 3/2 & -- & -- & 1 & 1 \\
Sonnet & 1/1 & 1/1 & -- & -- & -- & -- & -- & -- & -- \\
Luna & -- & -- & -- & -- & -- & 2 & 2 & 1 & 1 \\
Sol & 2/2 & 1/1 & 1/1 & -- & -- & -- & -- & -- & -- \\
MiMo & 3/1 & 2/2 & 2/2 & -- & 3/1 & 1 & 1 & 1 & 1 \\
Qwen & 1/1 & 1/1 & -- & -- & -- & -- & -- & -- & -- \\
\bottomrule
\end{tabular*}
\end{table}

\begin{table}[!htbp]
\caption{How ToolHop runs end after a false alarm (named backup) and after a correct flag with no backup, in \% of
runs. Correct and Wrong: the agent's final answer. Abstain: the agent says it cannot answer. No answer: the run stopped at the
reply-token or step limit.}
\label{tab:outcomes}
\footnotesize
\begin{tabular*}{\textwidth}{@{\extracolsep{\fill}}llrrrrrrrr@{}}
\toprule
 & & \multicolumn{4}{c}{False alarm, named backup} & \multicolumn{4}{c}{Flag, no backup} \\
\cmidrule(lr){3-6}\cmidrule(l){7-10}
Model & World & Correct & Wrong & Abstain & \begin{tabular}[b]{@{}c@{}}No\\answer\end{tabular} & Correct & Wrong & Abstain & \begin{tabular}[b]{@{}c@{}}No\\answer\end{tabular} \\
\midrule
Flash 1017 & Real & 88 & 11 & 0 & 1 & 57 & 37 & 1 & 5 \\
 & Fictional & 78 & 10 & 8 & 4 & 0 & 84 & 10 & 6 \\
Haiku & Real & 74 & 10 & 14 & 1 & 36 & 13 & 49 & 2 \\
 & Fictional & 40 & 6 & 54 & 0 & 0 & 8 & 92 & 0 \\
MiMo & Real & 79 & 7 & 0 & 14 & 67 & 8 & 0 & 25 \\
 & Fictional & 33 & 8 & 1 & 58 & 3 & 24 & 3 & 70 \\
\bottomrule
\end{tabular*}
\end{table}

\paragraph{Break-even ratio of a monitor}

A monitor in use would flag some failures and raise some false alarms, and our measures give a rough guide to when it helps. Let $p$ be
the share of tasks with a failure, $g$ the success a flag wins back on a task with a failure, and $a$ the cost of a
false alarm on a task without one. Let $r$ be the share of failures the monitor flags, and $f$ the share of tasks
without a failure on which it raises a false alarm. The monitor then gains $p\,r\,g$ and loses $(1-p)\,f\,a$, so it
helps when $r/f$ exceeds $(1-p)\,a / (p\,g)$. We call this bound the break-even ratio. \citet{vasudev2026accurate} state a condition of the same form for an
intervention that helps on failed runs and disrupts successful ones. With failures in 10\% of tasks and the named
backup, this break-even ratio is 1.4 on real ToolHop and 4.5 on the fictional copy (Table~\ref{tab:app-breakeven}).
A monitor whose flag names no fix and that flags failures twice as often as it raises false alarms ($r/f = 2$) would help on the real tasks but
hurt on the fictional ones. With no backup on the fictional copy, no monitor breaks even, because the flag wins
nothing back. A flag that names the fix changes this. Its false alarms cost so little that with failures in 5\% of
tasks the break-even ratio is at most 2.3 for each of the four models that ran it, computed per model on all 100
tasks (Table~\ref{tab:app-breakeven}).

These ratios assume one false alarm per run, at the place we tested, and flags that name the exact call that failed.
They pool three models on the 86 matching tasks. The cost of a false alarm differs widely by model, so the break-even
ratio does too. We ran no monitor.

\begin{table}[!htbp]
\caption{Break-even ratio of a monitor, $(1-p)\,a / (p\,g)$: how many times as often it must flag a failure as raise
a false alarm. Here $p$ is the share of tasks with a
failure, $g$ = flag $-$ failure only and $a$ = clean $-$ false alarm, in points. Upper part: pooled over Flash 1017, Haiku and MiMo on the 86
matching tasks. The last column is the 95\% interval at $p$ = 10\%. Lower part: the flag with a fix for each model that ran it, on all
100 tasks of each world, where $a$ is the cost of the same message on a correct result. A ratio of 0 means that this
false alarm costs nothing, so any monitor helps.}
\label{tab:app-breakeven}
\footnotesize
\begin{tabular*}{\textwidth}{@{\extracolsep{\fill}}llrrrrrl@{}}
\toprule
Backup & World & $g$ & $a$ & $p$ = 5\% & $p$ = 10\% & $p$ = 30\% & $p$ = 10\%, interval \\
\midrule
Named & Real & 41.9 & 6.6 & 3.0 & 1.4 & 0.4 & 0.9--2.0 \\
 & Fictional & 65.5 & 32.6 & 9.4 & 4.5 & 1.2 & 3.7--5.4 \\
Hidden & Real & 34.8 & 11.0 & 6.0 & 2.8 & 0.7 & 1.9--4.0 \\
 & Fictional & 57.6 & 36.4 & 12.0 & 5.7 & 1.5 & 4.8--6.7 \\
None & Real & 26.6 & 15.5 & 11.1 & 5.2 & 1.4 & 3.6--7.6 \\
 & Fictional & $-0.6$ & 39.7 & \multicolumn{4}{l}{none breaks even (the flag wins nothing back)} \\
\midrule
\multicolumn{8}{@{}l}{\textit{Flag with a fix, named backup, per model}} \\
Flash 1017 & Real & 53.7 & 3.2 & 1.1 & 0.5 & 0.1 & -- \\
 & Fictional & 81.5 & 3.0 & 0.7 & 0.3 & 0.1 & -- \\
Haiku & Real & 24.7 & 3.0 & 2.3 & 1.1 & 0.3 & -- \\
 & Fictional & 59.5 & 0.0 & 0 & 0 & 0 & -- \\
MiMo & Real & 39.3 & $-2.5$ & 0 & 0 & 0 & -- \\
 & Fictional & 69.0 & 6.5 & 1.8 & 0.9 & 0.2 & -- \\
Sol & Real & 51.0 & 0.0 & 0 & 0 & 0 & -- \\
 & Fictional & 71.0 & 0.0 & 0 & 0 & 0 & -- \\
\bottomrule
\end{tabular*}
\end{table}

\bibliographystyle{ACM-Reference-Format}
\bibliography{references}